\documentclass{article}
\usepackage{iclr2027_conference,times}

\usepackage{amsmath,amsfonts,bm}

\def\eqref#1{equation~\ref{#1}}

\def\1{\bm{1}}

\DeclareMathAlphabet{\mathsfit}{\encodingdefault}{\sfdefault}{m}{sl}
\SetMathAlphabet{\mathsfit}{bold}{\encodingdefault}{\sfdefault}{bx}{n}

\usepackage{hyperref}
\usepackage{url}
\usepackage{booktabs}
\usepackage{multirow}
\usepackage{graphicx}
\usepackage{microtype}
\usepackage{tikz}
\usepackage{wrapfig}
\usetikzlibrary{arrows.meta,positioning}
\usepackage{xcolor}
\usepackage{colortbl}
\usepackage{enumitem}
\usepackage{amsthm}
\newtheoremstyle{boldnote}
  {\topsep}   
  {\topsep}   
  {\normalfont} 
  {0pt}       
  {\bfseries} 
  {.}         
  { }         
  {\thmname{#1}\thmnumber{ #2}\thmnote{ (#3)}} 
\theoremstyle{boldnote}
\newtheorem{definition}{Definition}[section]

\newcommand{\nd}{{\tiny\textcolor{gray}{--}}}
\newcommand{\dci}[3]{{\tiny$#1$\,{\color{gray}[$#2$,\,$#3$]}}}

\usepackage[most]{tcolorbox}

\definecolor{insightbg}{HTML}{FCFAF1}
\usepackage{subcaption}

\definecolor{insightblue}{HTML}{365F79}
\definecolor{insightborder}{HTML}{90AABA}
\definecolor{insightbg}{HTML}{F4F8FA}

\newtcolorbox{insightbox}[1]{
    enhanced,
    colback=insightbg,
    colframe=insightborder,
    colbacktitle=insightblue,
    coltitle=white,
    title={#1},
    fonttitle=\bfseries\normalsize,
    boxrule=0.8pt,
    arc=2.5mm,
    left=7pt,
    right=7pt,
    top=6pt,
    bottom=6pt,
    toptitle=5pt,
    bottomtitle=5pt,
    before skip=8pt,
    after skip=8pt
}

\title{Stronger, Yet Not Better: \\ Demystifying Self-Distillation Initialization}

\author{
Leyao Wang \qquad
Rex Ying\thanks{Equal advising.} \qquad
Arman Cohan\footnotemark[1] \\
\texttt{\{leyao.wang.lw855,rex.ying,arman.cohan\}@yale.edu} \\
Yale University
}

\iclrfinalcopy

\usepackage{xcolor}
\definecolor{coral}{HTML}{E76F51}

\newcommand{\avgk}{\ensuremath{\operatorname{avg@8}}}
\newcommand{\passk}{\ensuremath{\operatorname{pass@8}}}
\newcommand{\jsd}{\ensuremath{\operatorname{JSD}}}

\begin{document}
\addtocontents{toc}{\protect\setcounter{tocdepth}{-1}}  

\maketitle

\ifdefined\nolinenumbers
    \nolinenumbers
\fi

\begin{abstract}

 On-policy self-distillation (OPSD) has emerged as a critical post-training paradigm for large language models (LLMs), providing token-level teacher supervision along the student’s own rollouts. In this paper, we show that OPSD is highly sensitive to its initial checkpoint and the type of privilege information, which we jointly call \emph{initialization}. Through hundreds of experiments across model scales, SFT checkpoints, and types of privilege information, we first challenge the common assumption that stronger students or teachers can lead to better distillation.
We then proposed two proxies to select the initialization. The first is problem-level complementarity, which measures how much teacher outer performs the student. The second is the teacher-student divergence at each token. Interestingly, the role of divergence depends on the training stage: within a short SFT, low divergence reflects learnable supervision, but once the model overfits, it instead indicates that little new to learn. 
Based on these findings, we introduce an intervention for better initialization: Low-Divergence SFT (LD-SFT), which upweights the tokens with relatively lower student-teacher divergence. Experiments show that LD-SFT yields better OPSD than vanilla SFT, indicating that OPSD initializations should be chosen or shaped for downstream distillation rather than for accuracy.  Code: \url{https://github.com/LWang-Laura/OPSD_Initialization}.

\end{abstract}
\begin{figure}[h]
    \centering
    \includegraphics[width=0.8\textwidth]{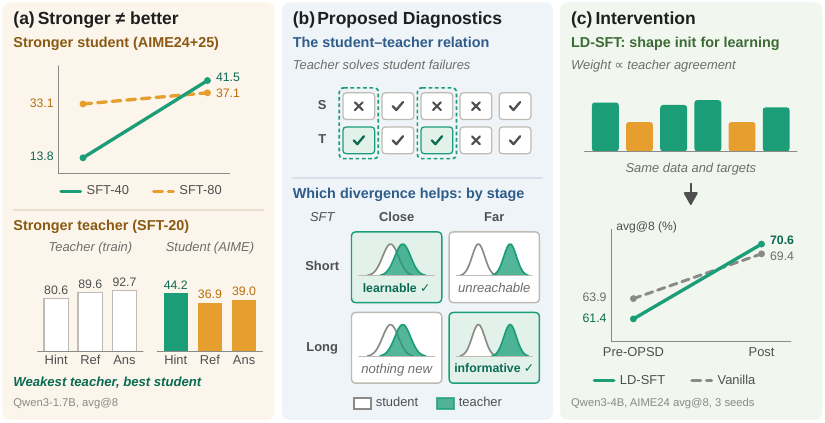}
   \caption{\textbf{Overview.}
\textbf{(a)} Stronger students or teachers do not guarantee better OPSD.
\textbf{(b)} We assess teacher correction of student failures and stage-wise divergence benefits.
\textbf{(c)} LD-SFT reweights SFT data by teacher agreement, improving post-OPSD accuracy.
}
    \label{fig:overview}
\end{figure}

\section{Introduction}

On-policy (self-)distillation (OPD/OPSD)have emerged as key techniques in modern large language model (LLM) post-training, providing token-level teacher supervision on student-generated rollouts~\cite{li2026rethinkingonpolicydistillationlarge,gu2026minillmonpolicydistillationlarge}. While such dense supervision offers more credit assignment and sample efficiency, it can also destabilize training. Prefix failure~\cite{jiang2026trajectory,xing2026trustregiononpolicydistillation} can occur when early errors in the student's rollout lead to states that the teacher can no longer correct. Reasoning style mismatch can also arise when student and teacher differ in reasoning patterns, causing stylistic rather than solution-critical tokens to dominate the divergence-based loss.

Recent work shows that SFT warm-up can alleviate OPD instability by narrowing the student–teacher gap in policy and reasoning patterns.
~\cite{liu2026simpleopd,li2026rethinkingonpolicydistillationlarge}. 
In OPSD, however, student and teacher share parameters, with only the teacher seeing privileged information. Thus, unlike in OPD, SFT warm-up changes both student and teacher rather than bringing them closer.

In this paper, we argue that OPSD training is shaped by the initial model state and the privileged information, which we jointly call \textit{initialization}. We show that initialization affects both the training and inference behavior of OPSD, with a significant boost in final model performance (Section~\ref{sec:why_initialization}). This leads us to ask: \textbf{\textit{what makes a good OPSD initialization, and how can we shape one?}}

Intuitively, one might expect a stronger student or teacher can yield better OPSD.
We further test this by comparing OPSD across different SFT checkpoints, Qwen3 model scales, and privileged-information types
(Section~\ref{sec:selection}). We find that while SFT on Qwen3 models with 60-100 steps can lead to stronger students, their downstream OPSD performance may plateau or degrade (Figure~\ref{fig:overview}(a));
On the teacher side, 
hint-conditioned teachers are less accurate than reference-conditioned ones but yield higher downstream OPSD scores.
We hypothesize that this is because accuracy measures the student and teacher separately, but the OPSD objective depends on their interaction. We then ask: \textit{will metrics that capture the student--teacher relationship be better proxies for initialization selection?}

We therefore propose two diagnostics: (1) \textit{problem-level complementarity}, which describes how much the teacher outperforms the student; and (2) \textit{token-level divergence}, which measures the per-token difference between student and teacher policies(Figure~\ref{fig:overview}(b) and Section~\ref{sec:ts_relation}). We find that, at the problem level, a larger teacher advantage over the student yields larger OPSD gains; at the token level, student--teacher divergence plays different roles across training stages. Specifically, with a short SFT warm-up, divergence negatively correlates with OPSD gains; but as SFT begins to overfit, this negative correlation weakens or even reverses (Section~\ref{subsec:divergence}). This suggests a trade-off between learnable and informative training signals: alignment with the teacher makes training signals easier to learn at early stages, but as the model overfits, low divergence instead indicates that the teacher offers little new information to the student.

Based on these findings, we propose an intervention strategy to improve initialization: \textit{Low-Divergence SFT (LD-SFT)}, an SFT variant that upweights tokens with relatively lower student--teacher divergence at the early training stage (Figure~\ref{fig:overview}(c) and Section~\ref{sec:ldsft}). We find LD-SFT yields better downstream OPSD with more significant gains: on Qwen3-4B, OPSD after LD-SFT gains 11.7 points on AIME24 versus 5.0 for vanilla SFT, reaching 72.9 versus 69.2. This highlights that OPSD initialization should be optimized for downstream distillation rather than for its own accuracy.

In summary, our contributions are threefold:
\begin{itemize}[leftmargin=*, rightmargin=0pt, itemsep=0pt, topsep=0pt]
\item We systematically examine OPSD initialization across model scales, SFT checkpoints, and privileged-information types, showing that stronger students or teachers do not yield better OPSD.
\item We identify two proxies for downstream OPSD gains: problem-level complementarity and token-level divergence, and show that the role of divergence changes with training stage.
\item We introduce an intervention for better initialization, Low-Divergence SFT, demonstrating that OPSD initialization should be optimized for downstream distillation rather than for its own accuracy.
\end{itemize}

\section{Does Initialization Matter for OPSD?}
\label{sec:why_initialization}

\subsection{Preliminaries}
\label{subsec:opsd_preliminaries}

\textbf{Notation.}
In OPSD~\citep{zhao2026selfdistilled}, a student $p_{\theta}(\cdot\mid x)$
samples $y=(y_1,\ldots,y_L)$, and a teacher $p_T$ conditioned on additional
privileged context $z$ supervises each prefix $y_{<t}$:
\begin{equation}
\label{eq:opsd_objective}
\mathcal{L}_{\mathrm{OPSD}}(\theta)
=
\mathbb{E}_{x,\, y\sim p_{\theta}(\cdot\mid x)}
\left[
\frac{1}{L}\sum_{t=1}^{L}
D\bigl(
p_T(\cdot\mid x,z,y_{<t}),\,
p_{\theta}(\cdot\mid x,y_{<t})
\bigr)
\right],
\end{equation}
where $D$ is the token-level discrepancy of \citet{zhao2026selfdistilled}.

\begin{definition}[OPSD Initialization]
\label{def:opsd_init}
An \emph{OPSD initialization} is a pair $\mathcal{I}=(\theta_0, r)$, where
$\theta_0$ is the \emph{pre-OPSD parent} (the checkpoint immediately
preceding OPSD) and $r\in\mathcal{R}$ is a \emph{privileged-information
configuration} specifying the teacher context $z_r(x)$ and its prompt
framing. Under $\mathcal{I}$, the student is initialized at $\theta_0$, and
the teacher is the frozen parent
$p_T(\cdot\mid x,z,y_{<t})=p_{\theta_0}(\cdot\mid x, z_r(x), y_{<t})$.
\end{definition}

In our experiments, $\theta_0=\theta^{\mathrm{SFT}}_{c}$ is the SFT
checkpoint after $c$ warm-up steps ($c=0$: base model), and
$\mathcal{R}=\{\textsc{Ref},\textsc{Ans},\textsc{Hint}\}$ provides a worked
solution, the final answer, or a short hint. Let
$\theta_{\mathrm{OPSD}}^{(s)}=\mathrm{OPSD}_{s}(\theta_0, r)$ be the student
after $s$ steps of Eq.~\eqref{eq:opsd_objective}. We measure the \emph{distillation gain}
$\Delta_{\mathrm{OPSD}}(\theta_0, r)
= A\bigl(\theta_{\mathrm{OPSD}}^{(s)}\bigr) - A(\theta_0)$,
where $A$ is the best or mean accuracy over
$s\in\{25,50,75,100\}$ (Appendix~\ref{app:checkpoint_selection}).

\textbf{Setup.} We study OPSD initialization on Qwen3-1.7B, 4B, and
8B~\citep{yang2025qwen3}, applying the same OPSD training on different steps of SFT.  SFT and OPSD
use the same training data from \emph{Openthoughts\_math\_30k\_opsd}~\citep{zhao2026selfdistilled,guha2025openthoughtsdatarecipesreasoning}. Following~\citet{zhao2026selfdistilled},
we evaluate them on the 60 AIME 2024/2025 problems with $K=8$
\textit{non-thinking} samples each, reporting $\operatorname{avg@}8$
(mean accuracy) and $\operatorname{pass@}8$ (fraction solved by any
sample). Implementation details are provided in Appendix~\ref{app:experimental_details}.

\begin{wrapfigure}{r}{0.5\textwidth}
    \centering
    \captionsetup{skip=2pt}

    \includegraphics[width=\linewidth]{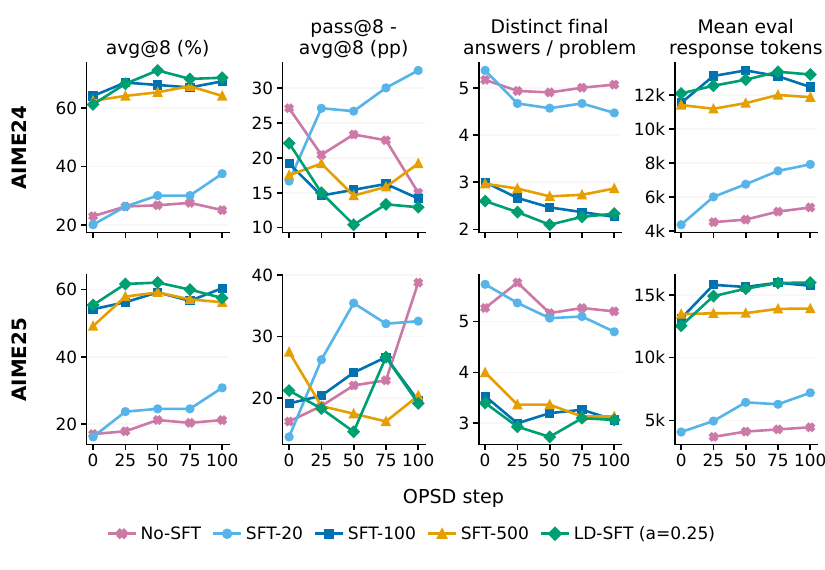}
    \caption{Answer accuracy, diversity, and length across OPSD steps on AIME24 and AIME25.}
    \label{fig:opsd_accuracy_diversity}


    \includegraphics[width=\linewidth]{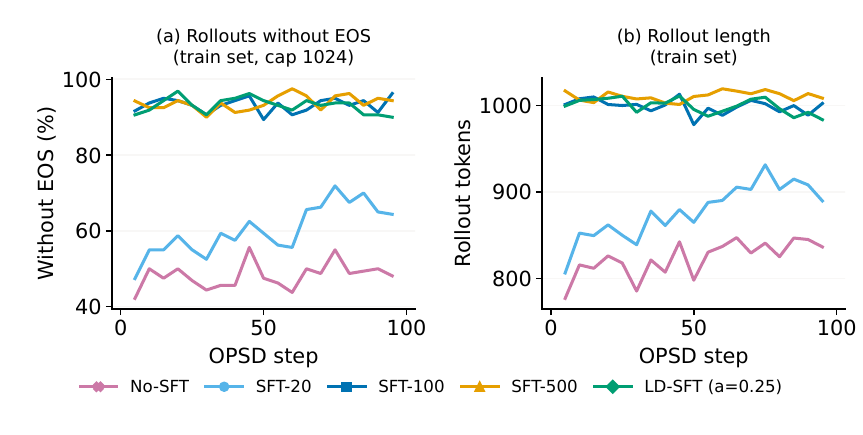}
    \caption{Rollout behavior during OPSD training.}
    \label{fig:opsd_rollouts}
\end{wrapfigure}





\subsection{Observations}

We first ask the most basic question: \textit{does initialization matter for OPSD? } We compare the training and inference behavior of OPSD initiated from the base model (No-SFT)
 and SFT checkpoints with 20, 100, and 500 training steps (SFT-20, SFT-100, SFT-500). All experiments in this subsection are run on Qwen3-4B.

\paragraph{SFT warm-up matters, but more is not necessarily better.} Figure~\ref{fig:opsd_accuracy_diversity} shows that OPSD from SFT-100 achieves more than twice of the OPSD from SFT-20 and No-SFT, indicating the benefit of SFT warm-up for OPSD. On the other hand, OPSD initiated from SFT-500 shows lower accuracy than that from SFT-100, demonstrating that excessive SFT may degrade the performance of downstream OPSD.

\textbf{Initialization changes the on-policy
trajectories used for distillation.}
Figure~\ref{fig:opsd_rollouts} shows that longer
SFT warm-ups increase the fraction of rollouts
truncated by the 1,024-token capacity.
While No-SFT and SFT-20 produce both completed responses, SFT-100 and SFT-500
predominantly exhaust the budget.
Thus, initialization can change students' prefixes supervised by the teacher and affect OPSD training dynamics.

\textbf{SFT warm-up makes OPSD's correct generations more consistent.}
SFT-100 and SFT-500 reach substantially higher avg@8 than No-SFT and SFT-20, with a narrower pass@8$-$avg@8 gap and fewer distinct answers per problem. In other words, after sufficient SFT warm-up, OPSD not only solves problems more often but converges on the correct answer more consistenly across samples.

In summery, these observations show that initialization can shape both training and inference behavior of OPSD. We further study the OPSD initialization through the three
questions: 
\textbf{Q1 (Section~\ref{sec:selection}). } Does stronger students or more accurate privileged teachers yield better OPSD?\textbf{ Q2 (Section~\ref{sec:ts_relation}).} If not, what diagnostics could we use to select and optimal OPSD initialization? \textbf{Q3 (Section~\ref{sec:ldsft}).} How to shape a good initialization based on these findings?

\section{Does a Stronger Initialization Lead to Better OPSD?}
\label{sec:selection}

Section~\ref{sec:why_initialization} shows that SFT warm-up shapes OPSD
outcomes, yet longer warm-up does not necessarily yield better OPSD. This raises a
broader question: \textbf{do stronger students and teachers lead to better
OPSD?} Conventional practice favors well-trained SFT checkpoints
and stronger teachers for
distillation~\citep{agarwal2024onpolicy,gu2026minillmonpolicydistillationlarge,li2025small}.
We test this assumption by examining how student accuracy  (Section~\ref{subsec:stud_opsd}) and teacher accuracy (Section\ref{subsec:teacher_adv}) impact the downstream OPSD.



\subsection{Do Stronger Students Lead to Better OPSD?}
\label{subsec:stud_opsd}

\begin{figure*}[h]
\centering
\begin{minipage}[t]{0.33\textwidth}
  \centering
  \includegraphics[width=\linewidth]{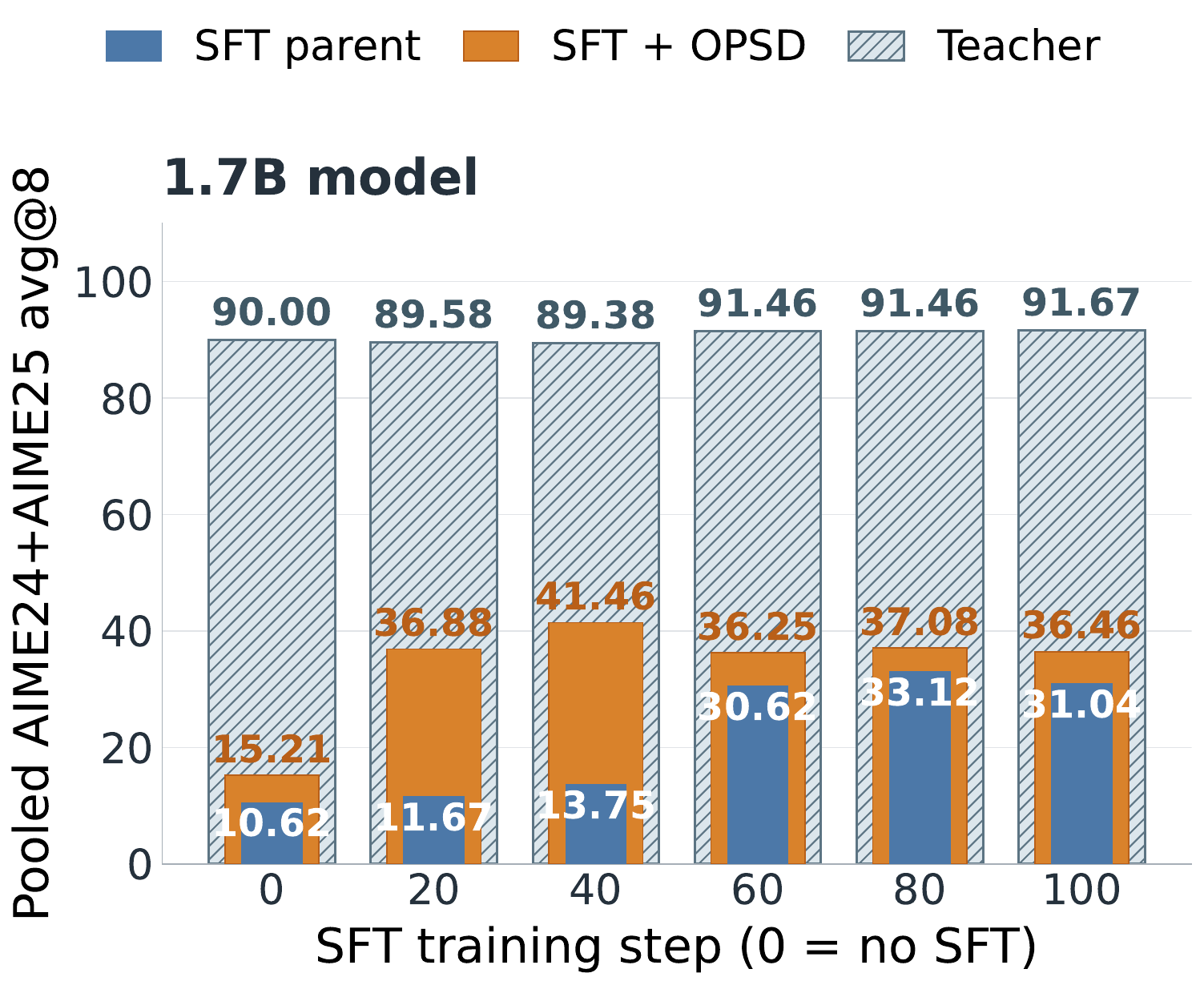}
  \smallskip
  \textbf{(a)} Qwen3-1.7B
\end{minipage}\hfill
\begin{minipage}[t]{0.33\textwidth}
  \centering
  \includegraphics[width=\linewidth]{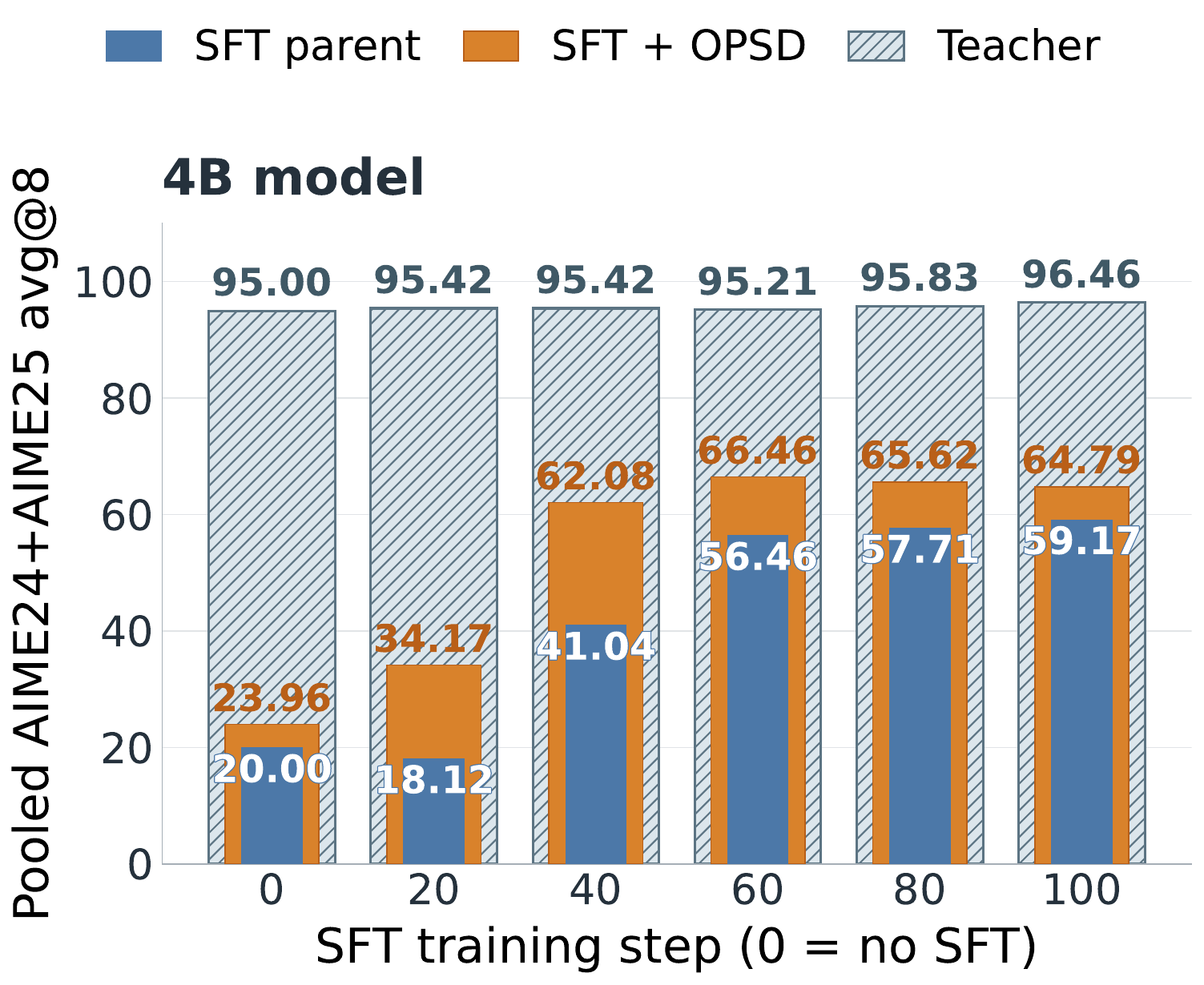}
  \smallskip
  \textbf{(b)} Qwen3-4B
\end{minipage}\hfill
\begin{minipage}[t]{0.33\textwidth}
  \centering
  \includegraphics[width=\linewidth]{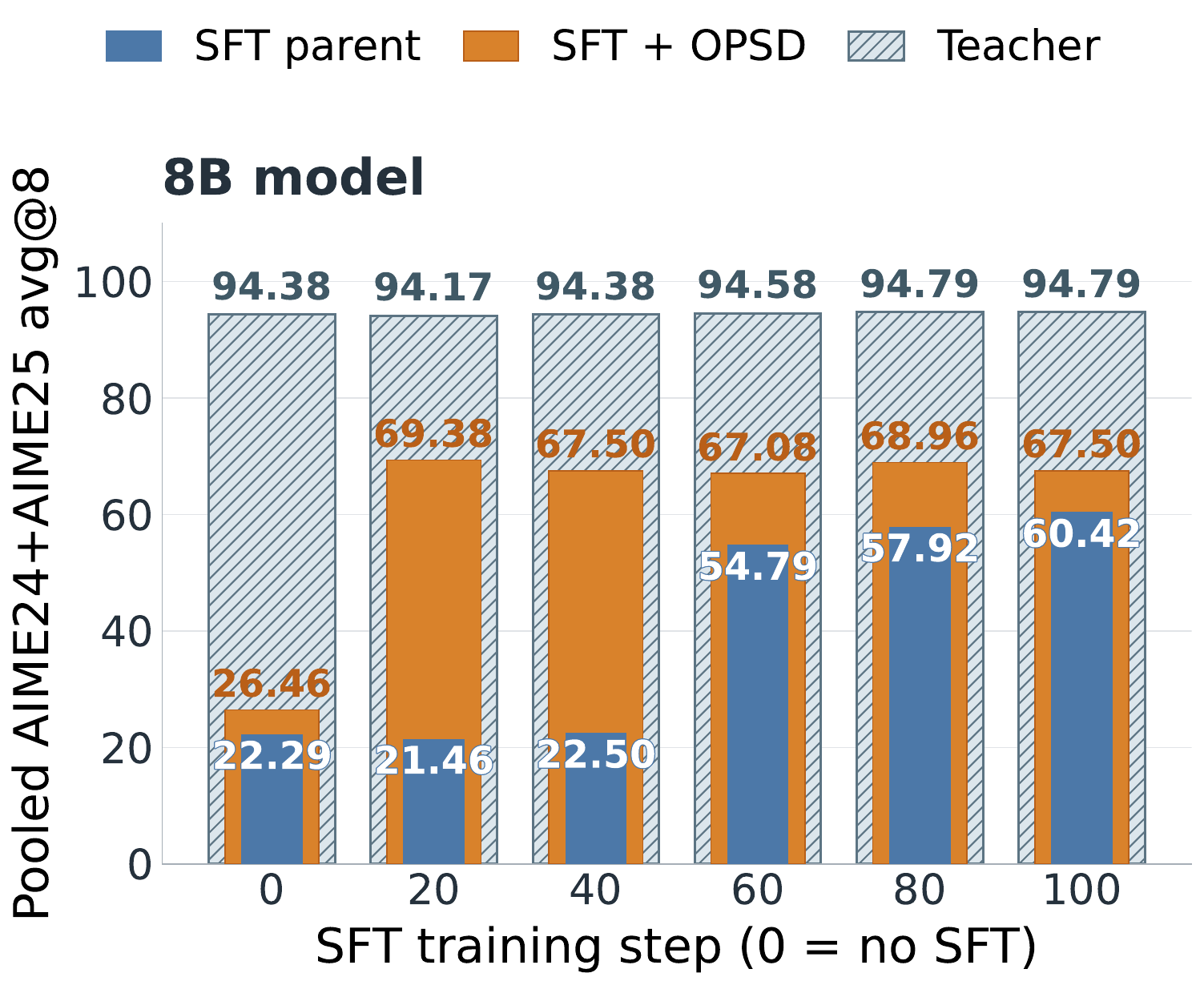}
  \smallskip
  \textbf{(c)} Qwen3-8B
\end{minipage}
\vspace{-2ex}
\caption
  {Stronger SFT parents or privileged teachers do not necessarily improve OPSD performance.
   We report avg@8 of SFT, OPSD checkpoints, and teachers .\protect\footnotemark}
  \label{fig:sft-opsd-competence}
 \end{figure*}

To study the how student accuracy impacts OPSD, we apply identical OPSD training to different SFT checkpoints, comparing their SFT accuracy, OPSD accuracy, and $\Delta_{\mathrm{OPSD}}$. Figure~\ref{fig:sft-opsd-competence} shows the results, with key findings summarized below.

\vspace{5pt}
\footnotetext{Teacher scores use training data; SFT/OPSD scores use held-out benchmarks, so they are not comparable.
}
\vspace{5pt}

\textbf{A short SFT warm-up stage can help OPSD even when it does not improve SFT accuracy.}
Across all three model sizes, SFT with only 20 steps substantially improve the OPSD outcomes, while barely changing the student’s own accuracy (and even slightly lowering it for 4B and 8B). This contrast is most pronounced for Qwen3-8B, where the best OPSD accuracy is more than doubled, suggesting that a short SFT can help distillation even when it doesn’t improve the student's accuracy.

\noindent\textbf{More SFT can improve SFT accuracy while saturating or hurting downstream OPSD.}
Figure~\ref{fig:sft-opsd-competence} shows that additional SFT can improve SFT accuracy while degrading OPSD performance.
For example, on Qwen3-1.7B, increasing warm-up steps from 40 to 80 raise SFT accuracy from 13.75 to 33.12 but lowers OPSD accuracy from 41.46 to 37.08.
Thus, higher SFT accuracy does not necessarily yield better OPSD performance.



\vspace{2ex}
\begin{figure*}[h!]
\centering
\begin{minipage}[t]{0.49\textwidth}
  \centering
  \includegraphics[width=\linewidth]{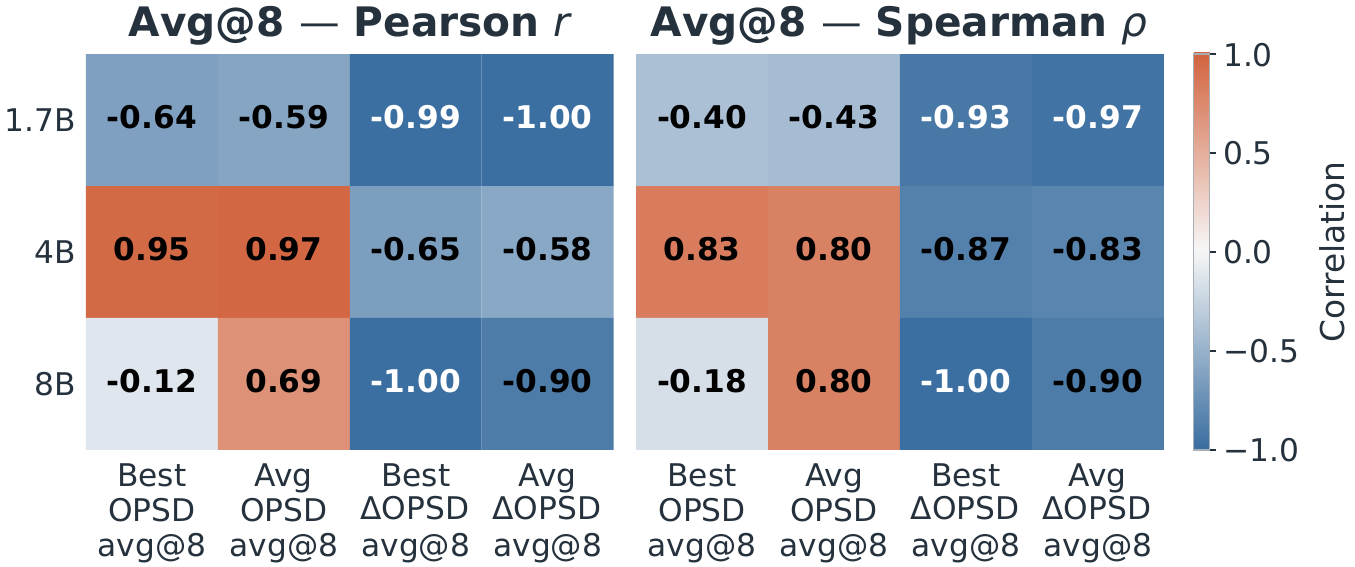}
  \smallskip
  \textbf{(a)} SFT \avgk{}
\end{minipage}\hfill
\begin{minipage}[t]{0.49\textwidth}
  \centering
  \includegraphics[width=\linewidth]{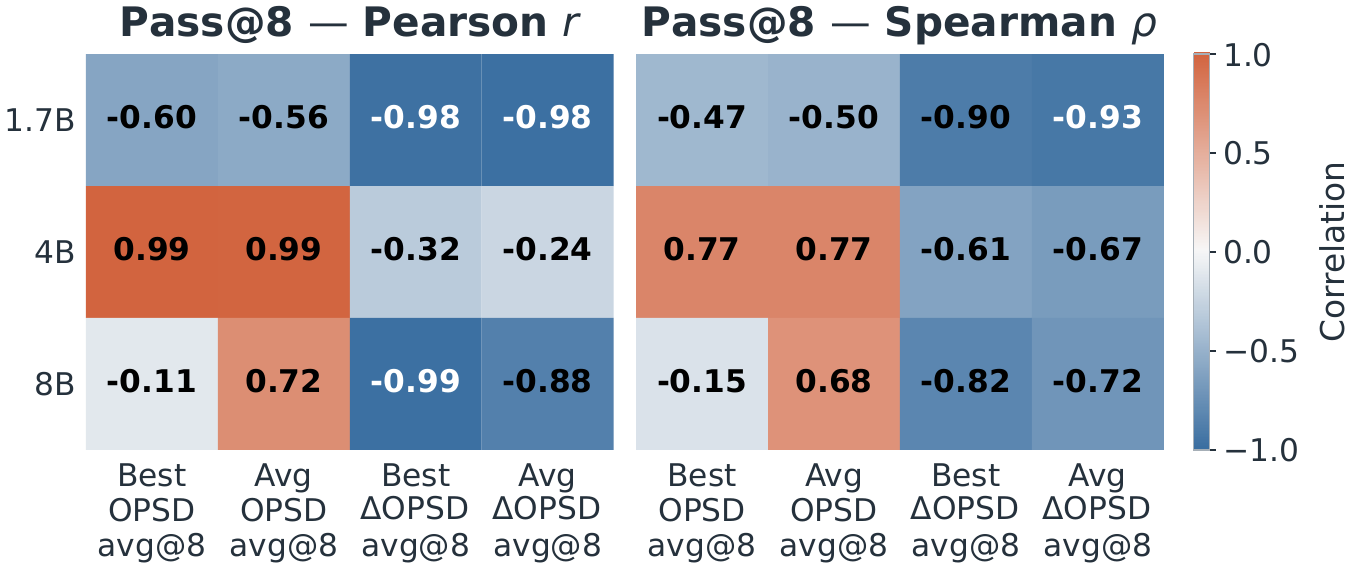}
  \smallskip
  \textbf{(b)} SFT \passk{}
\end{minipage}
\vspace{-2ex}
\caption{Correlations between SFT performance ((a) \avgk{}, (b) \passk{})
and downstream OPSD scores and gains across model sizes. Each panel shows
Pearson $r$ (left) and Spearman $\rho$ (right).}
\vspace{1ex}
\label{fig:sft-opsd-correlations}
\end{figure*}

\textbf{SFT accuracy is not a reliable predictor of its OPSD accuracy.}
To further quantify the relationship, we 
follow~\citet{kang2025quagmires} and correlate SFT accuracy with (i) OPSD outcomes and (ii) OPSD gain over the
starting point (Figure~\ref{fig:sft-opsd-correlations}). For avg@8, SFT accuracy shows inconsistent correlation with OPSD outcomes (Pearson $r = -0.64$, $0.95$, $-0.12$ for Qwen3-1.7B,
4B, and 8B), but consistently negative correlation with OPSD gain ($r = -0.99$, $-0.65$, $-1.00$). Pass@8 shows the same pattern. This might indicate that stronger SFT can leave less room for OPSD to improve, making SFT accuracy an unreliable predictor for OPSD performance.


\subsection{Do stronger teachers lead to higher OPSD performance?}
\label{subsec:teacher_adv}

\begin{figure}[h!]
\centering
\includegraphics[width=1\linewidth]{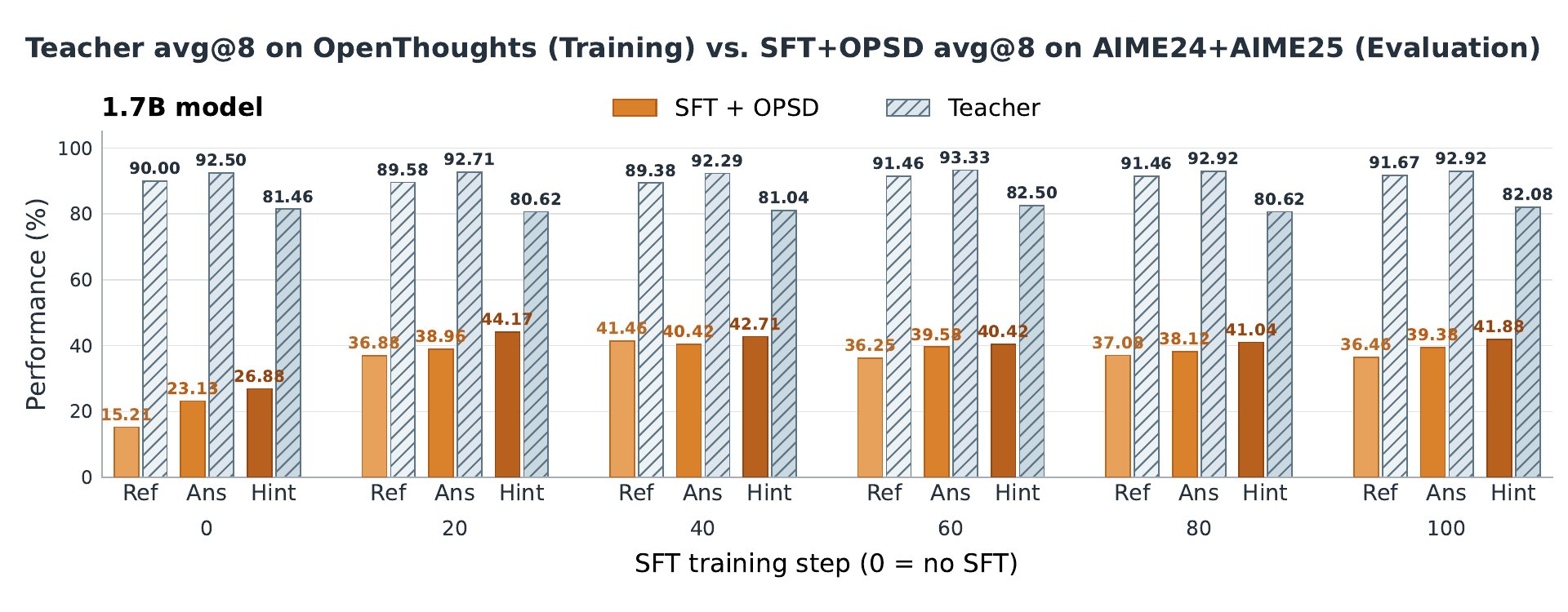}
\vspace{-5.5ex}
\caption{Teacher and student performance for Qwen3-1.7B across privileged-information types. For each SFT checkpoint, we report teacher avg@8 on OpenThoughts and SFT+OPSD student avg@8 on AIME24+AIME25 using reference (\textit{Ref}), answer (\textit{Ans}), and hint (\textit{Hint}). Higher teacher accuracy does not necessarily yield a stronger distilled student.
}
\vspace{1ex}
\label{fig:cross_rungs}
\end{figure}

Following prior works, we use teacher 
with one of three forms of privileged information:
\textbf{Reference} \citep{agarwal2024onpolicy}, a worked solution;
\textbf{Answer} \citep{shen2026purified}, the target answer only; or
\textbf{Hint} \citep{zhong2026sod}, a short insight from the solution (See Appendix~\ref{app:experimental_details} for details). To test whether stronger teachers can yield better OPSD, we compare teacher accuracy on OpenThoughts with SFT+OPSD student accuracy on AIME24+25 (both avg@8), across SFT checkpoints and privileged-information types. We present the results in \ref{fig:cross_rungs} and discuss the key findings below.

\textbf{Teacher accuracy is stably high across SFT checkpoints, but OPSD performance differs.} Figure~\ref{fig:sft-opsd-competence} compares teacher accuracy and downstream OPSD performance at each SFT checkpoint. Across all three model sizes and privilege information, SFT impacts teacher accuracy by less than 2 points but shifts OPSD performance by about 20--30 points. For example, from 0 to 100 SFT steps, Qwen3-1.7B's teacher accuracy increases only slightly from 90.0 to 91.7, while its OPSD performance rises substantially from 15.2 to 36.5.


\begin{wrapfigure}{r}{0.5\textwidth}
\centering
\vspace{-1ex}
\includegraphics[width=\linewidth]{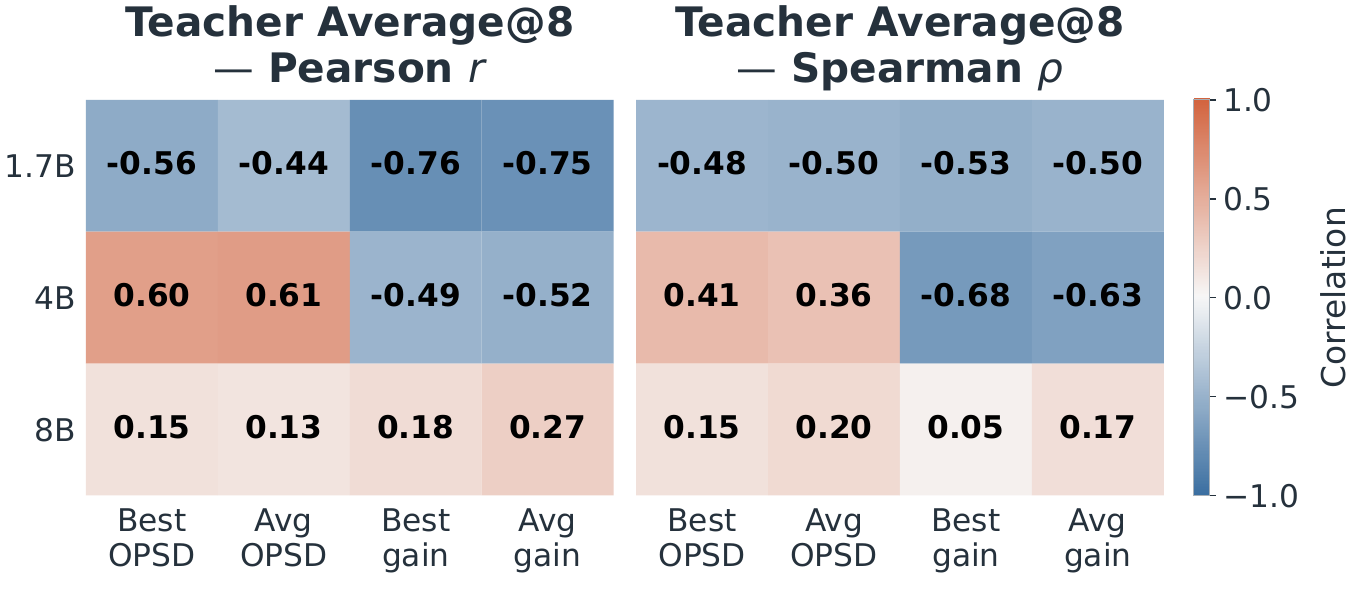}
\caption{Correlations between privileged-teacher \avgk{} and downstream
OPSD scores and gains.}
\vspace{-1ex}
\label{fig:teacher-avg-correlations}
\end{wrapfigure}

\textbf{The strongest privileged teacher is not always the best teacher for distillation.}
We next vary the privileged information while fixing SFT checkpoints. Figure~\ref{fig:cross_rungs} shows Qwen3-1.7B results; Qwen3-4B and Qwen3-8B appear in Appendix Figures~\ref{fig:cross_rung_4b} and~\ref{fig:cross_rung_8b}. 
Across settings, higher teacher accuracy does not imply a better OPSD student: at the 20-step Qwen3-1.7B checkpoint, the hint-conditioned teacher is the least accurate (80.6 vs.\ 89.6 reference) yet yields the best student (44.2 vs.\ 36.8). This This pattern aligns with findings from ~\cite{shen2026purified}: providing direct references might change teacher's reasoning patters, resulting the loss function dominated by style tokens;  hints, on the other hand,  keep teachers' policy close to the student, encouraging better OPSD training. We further study this via teacher--student divergence in Section~\ref{subsec:divergence}.

\textbf{Teacher accuracy is not consistently correlated with downstream OPSD performance.}
Figure~\ref{fig:teacher-avg-correlations} makes this more explicit. the correlation between teacher avg@8 and the best downstream OPSD score is inconsistent across students (Pearson $-0.66$, $0.47$, $-0.21$; Spearman $\rho=-0.63$, $0.09$, $-0.18$ for Qwen3-1.7B, 4B, and 8B). Teacher accuracy alone therefore does not determine OPSD performance. We hypothesize that what matters is how the teacher differs from the student, and whether that difference is useful to the student. We thus examine these teacher--student relationships in the next section.

\section{Is Teacher–Student Relationship Correlated with OPSD Gain?}
\label{sec:ts_relation}
Section~\ref{sec:selection} shows that neither student nor teacher accuracy
reliably predicts OPSD outcomes. We hypothesize that both measures fail because they evaluate teacher and student separately, while the OPSD objective actually depends on the teacher-student interaction (Eq.~\eqref{eq:opsd_objective}). This motivates us to ask: how does student--teacher relationship influence the downstream OPSD performance ?

\subsection{Proposed Diagnostics}
\label{subsec:diagnostics}

To answer the above question, we first characterize the student--teacher relationship in two aspects: (1) how much does the teacher outperform the student in problem-solving? (\textit{Problem-Level Complementarity}); and (2) how does the teacher differ from the student in the policy of token distribution? We propose metrics to qualify each aspect below (\textit{Token-Level Compatibility}).


\textbf{Problem-Level Complementarity.}
For teacher configuration $r$, let $a_i^{T_r}$ denote its success rate on problem $i$
over the $K$ teacher generations, and let $a_i^S$ denote the corresponding
student success rate. We define \textit{Teacher Advantage},
$A_r = \frac{1}{N}\sum_{i=1}^N \left(a_i^{T_r}-a_i^S\right)$, and \textit{Teacher Recovery},
$R_r = \sum_{i=1}^N w_i a_i^{T_r}$, where $w_i = \frac{1-a_i^S}{\sum_{j=1}^N (1-a_j^S)}$.
Teacher advantage measures the difference between the accuracy of teacher and student, while teacher recovery weights teacher accuracy with the normalized probability of student failure. Together, they show whether the teacher outperforms student overall and
whether its successes cover the student’s failures.

\textbf{Token-Level Compatibility.}
For student checkpoint $c$ and teacher's privilege information $r$, we sample a student response $y \sim S_c(\cdot \mid x)$ and, at
every token position $t$ of $y$, evaluate both student and teacher policies on the same prefix
$y_{<t}$. Only the teacher receives the privileged context $z_r$:
\(
p_t^T = p_{T_{c,r}}(\cdot\mid x,z_r,y_{<t})
\)
and
\(
p_t^S = p_{S_c}(\cdot\mid x,y_{<t}).
\)
We compute full-vocabulary reverse KL, which matches the OPSD objective
(Eq.~\eqref{eq:opsd_objective}):
$\overline{\mathrm{KL}}(S\Vert T) = \frac{1}{M}\sum_{(x,y,t)} \sum_{v\in\mathcal{V}} p_t^S(v)\log\frac{p_t^S(v)}{p_t^T(v)}$,
where $M$
is the total number of such response tokens (prompt tokens are excluded).
Because a few extreme values can dominate this average in KL Divergence , we also report
Jensen--Shannon divergence (JSD), which is bounded and symmetric and thus measures
overall disagreement more reliably:
$\overline{\mathrm{JSD}} = \frac{1}{M}\sum_{(x,y,t)} J_t$, with
$J_t = \frac{1}{2}D_{\mathrm{KL}}(p_t^T\Vert m_t) + \frac{1}{2}D_{\mathrm{KL}}(p_t^S\Vert m_t)$
and $m_t = \frac{1}{2}(p_t^T+p_t^S)$.

\subsection{Problem-Level Complementarity Predicts OPSD Gain}
\label{subsec:complementarity}

\begin{figure*}[h]
\centering
\begin{minipage}[t]{0.49\textwidth}
  \centering
  \includegraphics[width=\linewidth]{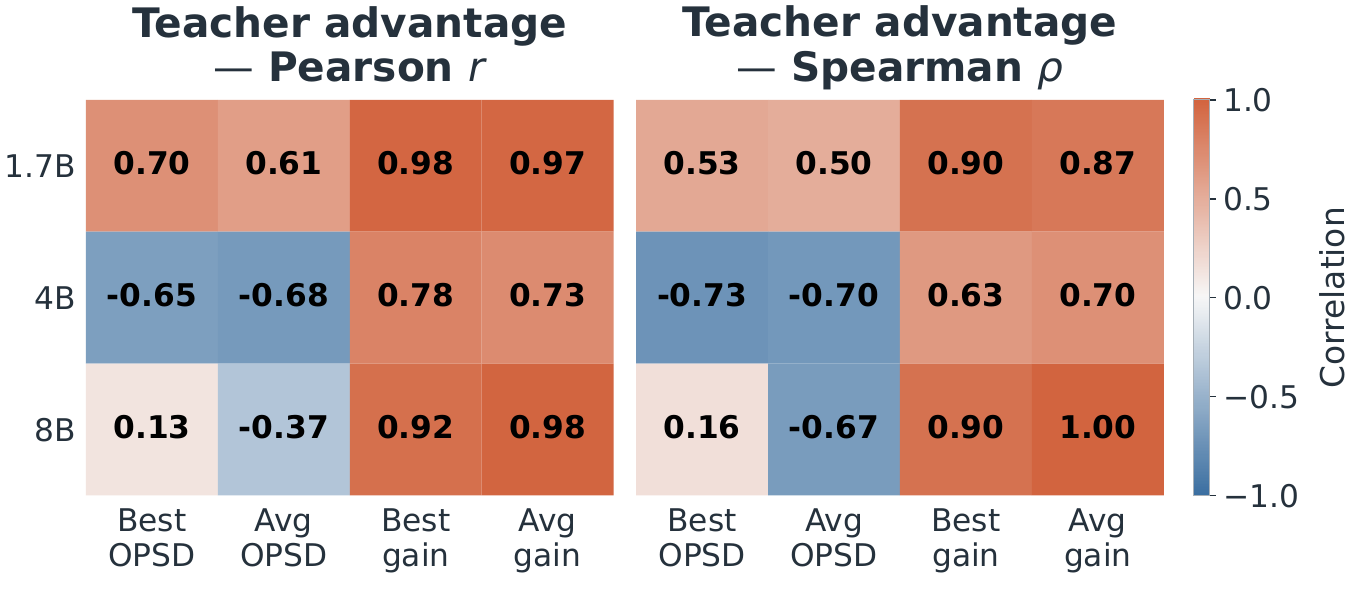}
  \smallskip
  \textbf{(a)} Teacher advantage
\end{minipage}\hfill
\begin{minipage}[t]{0.49\textwidth}
  \centering
  \includegraphics[width=\linewidth]{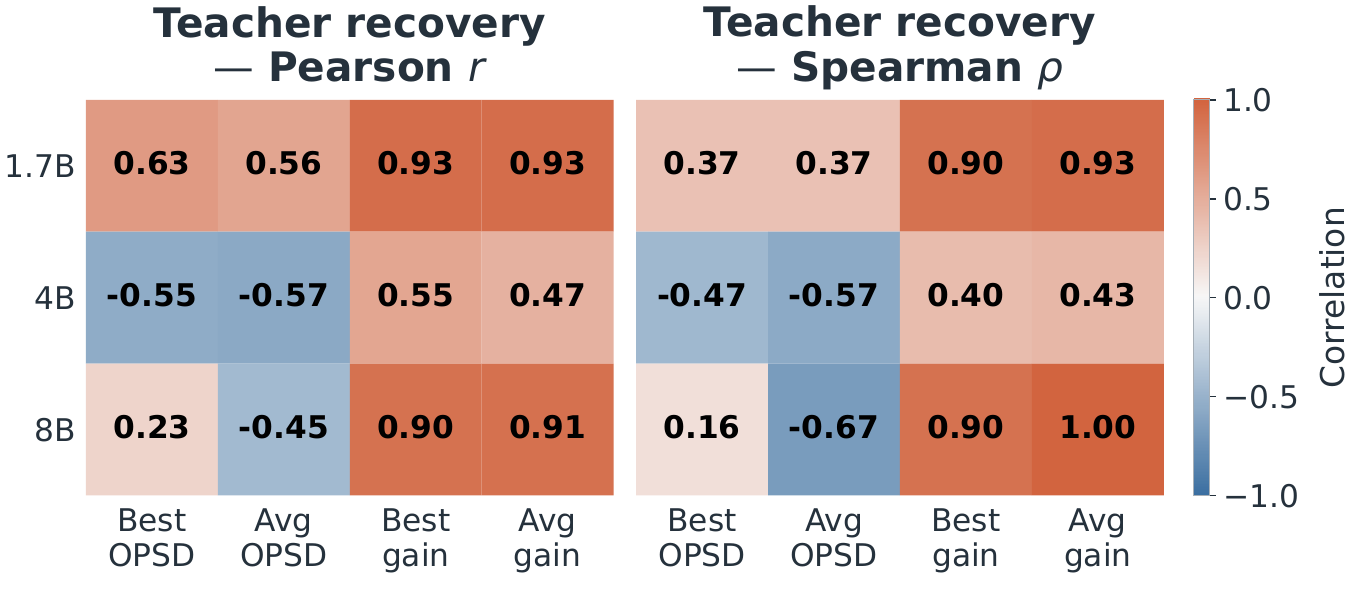}
  \smallskip
  \textbf{(b)} Teacher recovery
\end{minipage}
\vspace{-2ex}
\caption{
Teacher–student complementarity predicts OPSD gains. Pearson $r$ (left) and Spearman $\rho$ (right) measure correlations across model sizes.
}
\vspace{-1ex}
\label{fig:teacher-gap-correlations}
\end{figure*}

Figure~\ref{fig:teacher-gap-correlations} shows that OPSD gains correlate strongly with teacher advantage and recovery. For best OPSD gain, teacher advantage achieves $r=0.98$, $0.78$, and $0.92$ for the 1.7B, 4B, and 8B models, while teacher recovery achieves $r=0.93$, $0.55$, and $0.90$; similar trends hold across checkpoints. This suggests that distillation benefits depend more on \emph{where the teacher outperforms the student} than on absolute teacher strength. We call this \textit{teacher--student complementarity}: supervision is most valuable when the teacher succeeds where the student is weak.

\vspace{2ex}

\vspace{1.5ex}
\begin{figure*}[t]
\centering
\begin{minipage}[t]{0.49\textwidth}
  \centering
  \includegraphics[width=\linewidth]{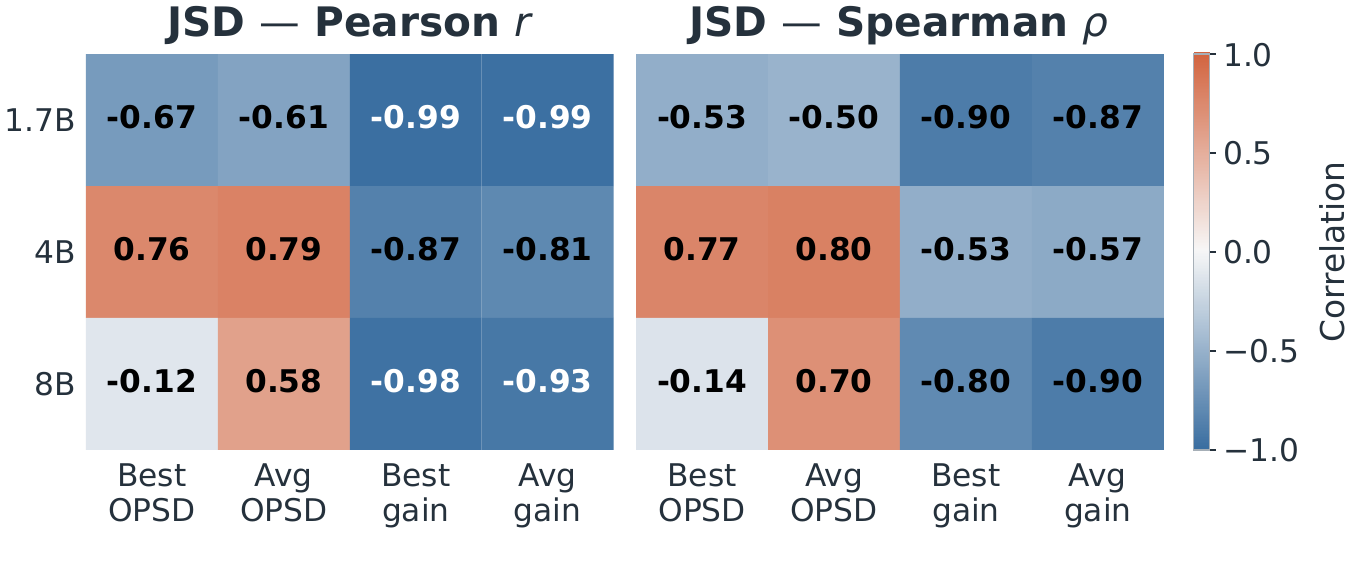}
  \smallskip
  \textbf{(a)} \jsd{}
\end{minipage}\hfill
\begin{minipage}[t]{0.49\textwidth}
  \centering
  \includegraphics[width=\linewidth]{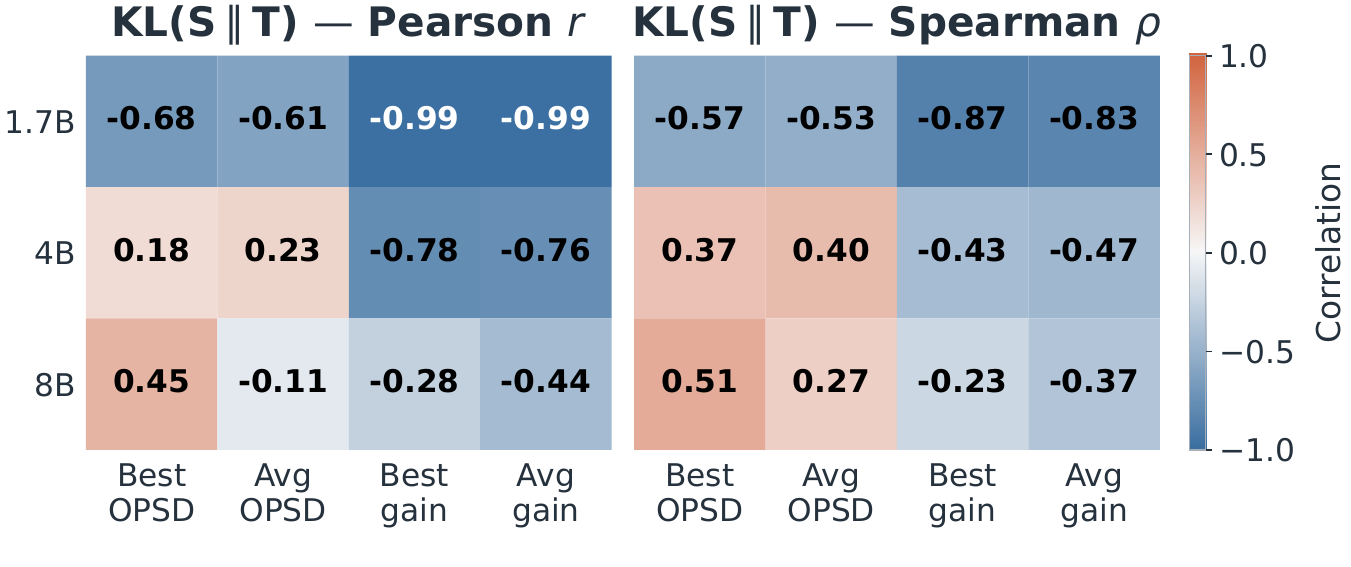}
  \smallskip
  \textbf{(b)} $D_{\mathrm{KL}}(p^S\Vert p^T)$
\end{minipage}
\vspace{-2.5ex}
\caption{
Token-level teacher–student divergence predicts short-SFT OPSD gains. Lower JSD and reverse KL correlate with larger gains across model sizes, especially JSD.
}
\vspace{-3ex}
\label{fig:divergence-correlations}
\end{figure*}

\subsection{The Effect of Token-Level Divergence Depends on the Training Stage}
\label{subsec:divergence}

\begin{wrapfigure}{5}{0.4\textwidth}
  \centering
  \includegraphics[width=\linewidth]{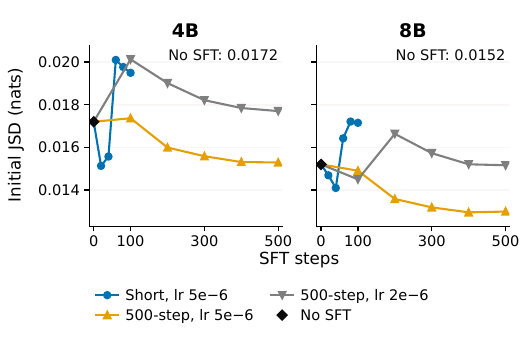}
  \vspace{-5ex}
  \caption{
JSD for 4B and 8B varies non-monotonically with SFT steps, learning rate, and training schedule.
  }
  \vspace{1ex}
  
  \label{fig:overtraining_jsd}
    \includegraphics[width=\linewidth]{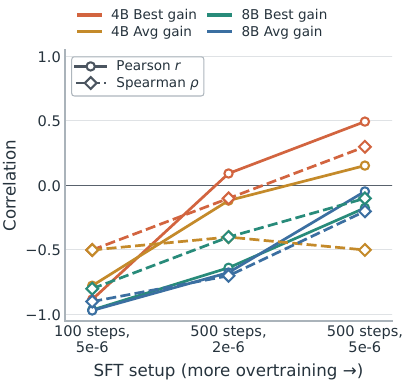}
  \vspace{-3ex}
  \caption{
The correlation between JSD and OPSD gain shifts from negative to positive as model gets overfit.
  }
  \vspace{-3ex}
  \label{fig:overtraining_jsd_gain}
\end{wrapfigure}


\textit{Complementarity} indicates whether the teacher has useful capability
beyond the student, but not whether the student can learn it. We
therefore use teacher--student divergence as a proxy for
policy compatibility. After short SFT (100 steps), lower divergence predicts
larger OPSD gains (Figure~\ref{fig:divergence-correlations}). Averaged
over privilege information types (Ref, Ans, and Hint), JSD correlates with best gain at $-0.99$,
$-0.87$, and $-0.98$ for 1.7B, 4B, and 8B. Reverse KL follows the same
trend ($-0.99$, $-0.78$, $-0.28$). Thus, for
underfit students, low divergence may reflect learnable signals that benefits OPSD.


\noindent\textbf{Divergence does not decrease monotonically with SFT.}
Under the short schedule, JSD first falls and then rises
(Figure~\ref{fig:overtraining_jsd}). For 4B, it goes from
$0.0172 \to 0.0151 \to 0.0201$ at steps 0, 20, and 60. For 8B, it drops
below its No-SFT value of $0.0152$, then rises from $0.0141$ to $0.0172$
between steps 40 and 80. Since JSD is computed on the student's own
rollouts $y\sim S_c(\cdot\mid x)$ (Eq.~\ref{eq:opsd_objective}), SFT changes both
$p^S_t$ and the prefixes $y_{<t}$ it is measured on. We hypothesize that early SFT aligns the
student with the teacher's CoT format, lowering JSD; Further SFT yields
long, mostly truncated rollouts (Figure~\ref{fig:opsd_rollouts}), on
which the teacher disagrees more. Longer training lowers
JSD again: 500 steps at $5\times10^{-6}$ reach $0.0153$ (4B) and
$0.0130$ (8B), while $2\times10^{-6}$ stays high. Low JSD can thus mean
two things: the teacher is easy to reach, or little remains to learn.

\noindent\textbf{Under longer SFT, low divergence no longer predicts
larger gains.}
The predictive role of divergence also depends on the training stage.
With the reference teacher, the JSD--gain correlation weakens or
reverses as SFT moves into over-training
(Figure~\ref{fig:overtraining_jsd_gain}): from $-0.884$ to $+0.093$ and
$+0.495$ for 4B, and from $-0.965$ to $-0.638$ and $-0.174$ for 8B.
We hypothesize that divergence trades off \textbf{compatibility} (\textit{can
the student use the signal?}) against \textbf{informativeness} (\textit{is there
anything left to learn?}). Early in SFT, compatibility is the bottleneck,
so lower divergence helps. Once the SFT overfit, the student already
matches much of the teacher, so the disagreement may carry the
useful signal. A good teacher should therefore be \emph{different enough
to be informative, yet close enough to be learnable}. 

\section{How to Shape a Good OPSD Initialization?}
\label{sec:ldsft}

Our analysis so far has identified two key findings
about OPSD initialization. We now synthesize these
findings into a design principle that motivates
our intervention.

\begin{insightbox}{Key Insights into OPSD Initialization}

\begin{enumerate}[
    leftmargin=*,
    itemsep=5pt,
    topsep=0pt,
    parsep=0pt
]

\item \textbf{Stronger initialization does not guarantee
better distillation:}
Higher student or teacher accuracy does not necessarily
translate into better downstream OPSD performance.

\item \textbf{Teacher--student relationships predict OPSD gains:}
Problem-level teacher advantage and token-level
teacher--student divergence are strongly associated
with downstream OPSD gains, although the role of
divergence depends on the training stage.

\item \textbf{Implication for initialization design:}
Taken together, these findings suggest that an
effective OPSD initialization should balance
two properties: (1) sufficient initial capability
and (2) a teacher--student relationship that
enables substantial further improvement
through distillation.

\end{enumerate}

\end{insightbox}

Guide by this principle, we aim to propose an new intervention strategy on SFT that could emphasize the teacher-student relationship to enhance the OPSD gain, while also keep the starting capacity comparable. Such intervention also further strength the correlation and signifies and the practical value of our findings in real-world LLM post-training. The details of the intervention is discussed in the next subsection.

\subsection{Low-Divergence Supervised Fine-Tuning (LD-SFT)}


Section~\ref{subsec:divergence} shows that lower teacher--student divergence leads to larger OPSD gains under short SFT. 
We therefore propose \textbf{LD-SFT}, 
which makes SFT training empahsize low-divergence tokens by assigning them higher loss weights. 
This distinguishes our approach from existing OPD/OPSD warm-up methods, which typically modify the training data or the OPSD objective. Examples include training the student on teacher's CoTs \citep{liu2026simpleopd}, using teacher-rewritten student rollouts \citep{jiang2026trajectory}, and combining student's SFT with teacher's RLVR \citep{zhu2026manyfaces}. LD-SFT instead changes only how a fixed supervised signal is distributed across tokens. To keep the initial capability of the starting point comparable, we use \textit{rank normalization} to keep all weighting quantities are detached and \textit{renormalization} to preserve the loss scale. Details are discussed below.

For each target token $t$, we compute
$
D_t = \operatorname{JSD}\!\left(p_T(\cdot\mid s_t,z),\, p_\theta(\cdot\mid s_t)\right),
$
where $p_\theta$ is the student and $p_T$ is the same model run without gradients and conditioned on the reference solution $z$. $D_t$ thus measures how far the student is from a solution-informed prediction. 
Because divergences are heavy-tailed, we replace $D_t$ with its percentile rank $\hat D_t$ among the batch's supervised tokens, define a reachability score $R_t = \exp(-\hat D_t/\tau)$, and form centered weights
$
w_t = \max\!\left(1+\alpha(R_t-\bar R),\, w_{\min}\right),
$
where $\alpha$ sets the reweighting strength and $w_{\min}$ bounds the suppression of high-divergence tokens. 

\textit{Rank normalization }keeps the weights insensitive to the scale of $D_t$ as training proceeds. High-divergence tokens also tend to have higher cross-entropy, so naive reweighting shrinks the gradient. We therefore apply \textit{renormalization} to preserve the loss scale:
$
\mathcal{L}_{\text{LD-SFT}} = \frac{1}{N}\sum_t \tilde w_t\,\mathrm{CE}_t$, where
$\tilde w_t = w_t\,\frac{\sum_j \mathrm{CE}_j}{\sum_j w_j\,\mathrm{CE}_j},
$
with the normalizer's CE terms detached. This keeps the effective step size close to vanilla SFT (Figure~\ref{fig:alpha-loss-grad-comparison}), so downstream differences can be attributed to token allocation rather than to a changed learning.

\subsection{Empirical Evaluation}
\label{subsec:ldsft_eval}

\subsubsection{Experiment Setup}
\label{subsubsec:ldsft_setup}

We follow the experiment setup of Section~\ref{subsec:opsd_preliminaries}. All SFT variants are trained for 100 steps, matching the short-warm-up regime where lower teacher--student divergence predicts larger downstream OPSD gains. We evaluate LD-SFT on AIME24, AIME25, and HMMT25 using \textit{nonthinking} mode of Qwen3 models and compare it against two groups of baselines. The first group modifies the SFT stage: \textbf{Vanilla SFT} (no reweighting), \textbf{Random-SFT} (random reweighting), \textbf{Easy-SFT} (weighting by low CE loss), and \textbf{High-Divergence SFT (HD-SFT)} (high-divergence weighting). The second group keeps the Vanilla SFT initialization and  but modifies distillation for better teacher-student alignment, such as \textbf{EMA OPSD} \cite{zhao2026selfdistilled} and \textbf{Top-$k$ OPSD} \cite{zhao2026selfdistilled}, testing whether changing OPSD alone can match the gains from the LD-SFT initialization. See Appendix~\ref{app:ldsft_baselines} for details.

\subsubsection{Results}

\begin{wrapfigure}{r}{0.5\textwidth}
    \centering
    \includegraphics[width=\linewidth]{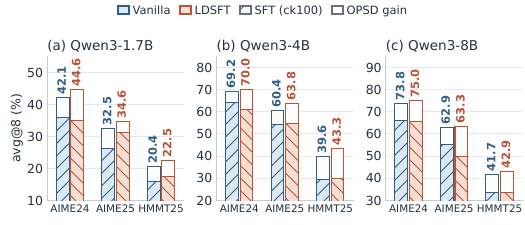}
   \caption{LD-SFT improves OPSD initialization.}
    \label{fig:opsd_comparison}
\end{wrapfigure}

\textbf{Across-scale effectiveness. } Figure~\ref{fig:opsd_comparison} compares Vanilla SFT and LD-SFT before and after OPSD across Qwen3-1.7B, 4B, and 8B, using their optimal $\alpha$ (0.5, 1.0, and 0.75). LD-SFT+OPSD consistently outperforms Vanilla SFT+OPSD across all scales and benchmarks, despite comparable or weaker pre-OPSD performance. This suggests LD-SFT provides a more effective initialization for OPSD. Unless otherwise stated, we use Qwen3-4B for experiments below.

\begin{wrapfigure}{r}{0.5\textwidth}
\centering
\vspace{-10pt}
\includegraphics[width=\linewidth]{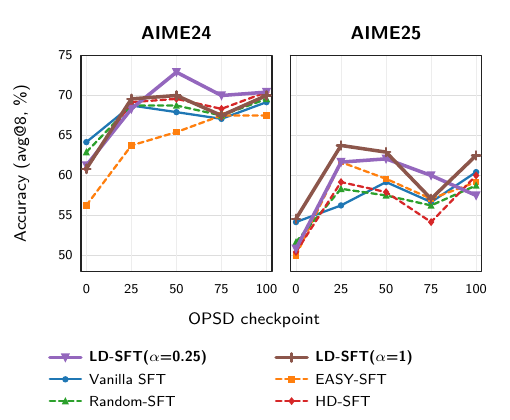}
\caption{Comparison of downstream OPSD avg@8 on AIME24/25 across checkpoints under different initialization strategies on Qwen3-4B.}
\label{fig:sft_variants_aime}
\end{wrapfigure}

\textbf{Improvement throughout OPSD training.}
To understand where these improvements arise, Table~\ref{tab:opsd-reference-checkpoints} and Figure~\ref{fig:sft_variants_aime} further compare SFT initializations and downstream OPSD training trajectories on Qwen3-4B. The best LD-SFT+OPSD results reach avg@8 scores of \textbf{72.92}, \textbf{63.75}, and \textbf{43.33} on AIME24, AIME25, and HMMT25, compared to 69.17, 60.42, and 39.58 for Vanilla SFT+OPSD. These improvements come from larger gains during OPSD, not necessarily higher initial accuracy. For example, on AIME24, LD-SFT ($\alpha=0.25$) starts below Vanilla SFT (61.25 vs.\ 64.17) but improves more after OPSD (\textbf{+11.67} vs.\ \textbf{+5.00}), achieving a higher final score. Similar results hold on AIME25 (\textbf{+11.25} vs.\ \textbf{+6.25}) and HMMT25 (\textbf{+13.33} at $\alpha=1$). These results suggest that LD-SFT provides a better initialization for learning during OPSD. Three-seed results are provided in Appendix~\ref{sec:multiseed-opsd} (Table~\ref{tab:multiseed-opsd}).

\textbf{Comparison with alternative SFT warm-ups.}
We next examine whether the gains stem from token reweighting in general or from the low divergence weighting used by LD-SFT. As shown in Table~\ref{tab:opsd-reference-checkpoints} and Figure~\ref{fig:sft_variants_aime}, Random-SFT, Easy-SFT, and HD-SFT all improve over their respective initializations during OPSD, but none matches the best LD-SFT results across the three benchmarks. Easy-SFT achieves large OPSD gains (+11.25 on AIME24, +11.67 on AIME25) but remains weaker overall because of its lower SFT score. LD-SFT instead preserves stronger initial capability while retaining room for OPSD improvement. Thus, the goal is not simply to maximize OPSD gain, but to start from a strong parent that can still improve substantially during OPSD.

\textbf{Comparison with OPSD variants.} Finally, we test whether LD-SFT can outperform OPSD variants designed to improve teacher--student alignment: Top-$k$ OPSD, which distills only high-alignment teacher tokens, and EMA OPSD, which allows teacher co-evolve with the student. From Vanilla SFT, Top-$k$ OPSD reaches 71.25/62.08/41.67 on AIME24/AIME25/HMMT25, while LD-SFT + standard OPSD reaches 72.92/63.75/43.33. Thus, improving teacher--student alignment during OPSD helps, but shaping the initialization can be even more effective.

\begin{table*}[h]
  \centering
\scriptsize
  \setlength{\tabcolsep}{3pt}
  \setlength{\aboverulesep}{0.2ex}
  \setlength{\belowrulesep}{0.3ex}
  \renewcommand{\arraystretch}{1.0}
   \vspace{-2ex}
\caption{
OPSD results of Qwen3-4B with reference conditioning; all SFT variants are trained for 100 steps as initialization, and select the best OPSD checkpoint.
$\Delta$: avg@8 OPSD gain over the initialization; gray brackets show 95\% paired-bootstrap CIs.
\textbf{Bold}: best; \underline{underlined}: second best.
}
  \vspace{-2ex}
  \label{tab:opsd-reference-checkpoints}
  \begin{tabular}{@{}l *{3}{rc}@{}}
    \toprule
    & \multicolumn{2}{c}{AIME 2024}
    & \multicolumn{2}{c}{AIME 2025}
    & \multicolumn{2}{c}{HMMT 2025} \\
    \cmidrule(lr){2-3}\cmidrule(lr){4-5}\cmidrule(l){6-7}
    Checkpoint
      & avg@8 & $\Delta$ & avg@8 & $\Delta$
      & avg@8 & $\Delta$ \\
    \midrule
    No SFT (Base)
      & 22.92 & \nd & 17.08 & \nd & 11.67 & \nd \\
    + OPSD
      & 27.50 & \dci{+4.58}{-0.42}{+10.00}
      & 21.25 & \dci{+4.17}{+0.00}{+7.50}
      & 15.00 & \dci{+3.33}{+0.83}{+6.67} \\
    \midrule
    Vanilla SFT
      & 64.17 & \nd & 54.17 & \nd & 29.58 & \nd \\
    + OPSD
      & 69.17 & \dci{+5.00}{-0.42}{+10.83}
      & 60.42 & \dci{+6.25}{-0.42}{+12.92}
      & 39.58 & \dci{+10.00}{+2.92}{+17.92} \\
    \hspace{0.5em}+\,EMA OPSD
      & 70.00 & \dci{+5.83}{+0.00}{+12.08}
      & 58.75 & \dci{+4.58}{-2.92}{+12.08}
      & 39.17 & \dci{+9.58}{+4.17}{+15.83} \\
    \hspace{0.5em}+\,Top-$k$ OPSD
      & \underline{71.25} & \dci{+7.08}{+2.08}{+12.92}
      & \underline{62.08} & \dci{+7.92}{+2.08}{+14.58}
      & \underline{41.67} & \dci{\underline{+12.08}}{+5.42}{+19.58} \\
    \midrule
    Random-SFT
      & 62.92 & \nd & 51.67 & \nd & 31.67 & \nd \\
    + OPSD
      & 69.58 & \dci{+6.66}{+0.83}{+12.50}
      & 58.75 & \dci{+7.08}{+1.67}{+13.33}
      & 41.25 & \dci{+9.58}{+4.58}{+15.42} \\
    \midrule
    Easy-SFT
      & 56.25 & \nd & 50.00 & \nd & 34.58 & \nd \\
    + OPSD
      & 67.50 & \dci{\underline{+11.25}}{+5.42}{+17.50}
      & 61.67 & \dci{\mathbf{+11.67}}{+2.92}{+20.83}
      & 40.42 & \dci{+5.83}{+1.67}{+10.83} \\
    \midrule
    HD-SFT
      & 60.83 & \nd & 50.42 & \nd & 35.00 & \nd \\
    + OPSD
      & 70.42 & \dci{+9.59}{+2.92}{+17.08}
      & 60.00 & \dci{+9.58}{+3.33}{+16.67}
      & 38.75 & \dci{+3.75}{-1.67}{+10.00} \\
    \midrule
    \rowcolor{blue!6}
    LD-SFT{} ($\alpha{=}0.25$)
      & 61.25 & \nd & 50.83 & \nd & 30.42 & \nd \\
    \rowcolor{blue!6}
    + OPSD
      & \textbf{72.92} & \dci{\mathbf{+11.67}}{+4.58}{+19.17}
      & \underline{62.08} & \dci{\underline{+11.25}}{+5.42}{+17.92}
      & 39.58 & \dci{+9.17}{+1.67}{+16.67} \\
    \midrule
    \rowcolor{blue!6}
    LD-SFT{} ($\alpha{=}1$)
      & 60.83 & \nd & 54.58 & \nd & 30.00 & \nd \\
    \rowcolor{blue!6}
    + OPSD
      & 70.00 & \dci{+9.17}{+0.42}{+19.17}
      & \textbf{63.75} & \dci{+9.17}{+3.33}{+15.00}
      & \textbf{43.33} & \dci{\mathbf{+13.33}}{+6.25}{+21.25} \\
    \bottomrule
  \end{tabular}
\end{table*}

\subsubsection{How Does LD-SFT Affect OPSD Dynamics?}
\label{subsec:ldsft_dynamics}

Beyond studying final scores, we also examine
how LD-SFT affects training and inference behaviour of  OPSD, revisiting Figures \ref{fig:opsd_accuracy_diversity} and \ref{fig:opsd_rollouts}.
We compare LD-SFT
with vanilla SFT (SFT-100) using the same 100-step initialization. Below is our finding.

\paragraph{Comparable Rollout Behavior and Improved Answer Consistency.}
LD-SFT and SFT-100 exhibit similar rollout behavior, with approximately
93\% of training rollouts truncated at the 1,024-token capacity. This indicates that LD-SFT has little effect
on response length or truncation during training. On the other hand, OPSD
substantially improves answer consistency at inference-time. On AIME24, 50 steps of OPSD
raise LD-SFT's $\mathrm{avg}@8$ from $61.25\%$ to $72.92\%$ while
maintaining $\mathrm{pass}@8$ at $83.33\%$, narrowing the gap from
$22.08$ to $10.41$ points. Meanwhile, distinct final answers per
problem decrease from $2.60$ to $2.10$, entirely due to fewer
incorrect answers ($1.77 \rightarrow 1.27$). 
These results suggest that LD-SFT makes correct generation of downstream OPSD more frequently and consistent than vanilla SFT.

\section{Related Work}

\textbf{OPD/OPSD Supervision Vulnerability.}
Because OPD/OPSD trains on student-generated prefixes, it inherits the
student's state distribution:
early errors can cause \emph{prefix failure} \citep{jiang2026trajectory},
off-distribution prefixes amplify supervision noise
\citep{fu2026revisiting,xu2026baton,li2026curriculum}, and mismatched
teachers destabilize training \citep{zhu2026manyfaces,wang2026demystifying}.
Stronger teachers may not
help weaker or differently reasoning students
\citep{li2025small,li2026rethinkingonpolicydistillationlarge,liu2026simpleopd},
and in OPSD, privileged context can yield non-transferable signals
\citep{shen2026purified} without reliably improving supervision
\citep{shrestha2026rethinking}.

\textbf{Warm-up before OPD/OPSD.}
SFT warm-ups for OPD/OPSD can mitigate the above vulnerability: student SFT and teacher
RLVR reduce mismatch \citep{zhu2026manyfaces}, LoRA SFT on
teacher-compatible reasoning enables effective OPD
\citep{liu2026simpleopd}, rollout repair mitigates prefix failure
\citep{jiang2026trajectory}, and OPSD after SFT and RLVR compresses
acquired reasoning \citep{kim2026opsdcompresses}.

\textbf{Checkpoint selection for staged post-training.}
Higher SFT accruacy does not mean better downstream RL; rather, large-$k$ pass@$k$ better predict gains
\citep{kang2025quagmires}, motivating downstream-aware weighting in PEAR
\citep{zhang2026pear}. Intermediate models should thus be judged by
their benefit to subsequent training.

\section{Conclusion}
A good OPSD initialization is not simply the strongest student or most accurate teacher. Gains are larger when the teacher succeeds where the student fails and provides supervision close enough for the student to use. This reveals a training-dependent tradeoff between informativeness and usability. Building on this insight, we introduce LD-SFT, a divergence-aware warm-up that outperforms standard SFT for OPSD. Overall, initialization should be chosen by expected OPSD improvement, not standalone model strength.

\clearpage

\section*{Reproducibility Statement}

We provide detailed information needed to reproduce our experiments in
Appendix~\ref{app:experimental_details}. This includes the model checkpoints
and SFT initialization procedure (Appendix~\ref{app:sft_setup}), training data
and data splits (Appendix~\ref{app:training_data}), privileged-teacher
construction and OPSD training configuration
(Appendix~\ref{app:opsd_training}), and the evaluation protocol
(Appendix~\ref{app:evaluation}). We specify optimization hyperparameters,
sampling parameters, checkpoint-selection procedures, and the definitions of
the teacher--student diagnostics used in our analyses. Definitions of the
LD-SFT control objectives and alternative OPSD variants are provided in
Appendix~\ref{app:ldsft_baselines}.

\section*{Ethics Statement}

Our experiments use publicly available pretrained language models and
mathematical reasoning datasets and benchmarks. The study does not involve
human subjects or the collection of private or sensitive personal data. Our experiments focus on mathematical
reasoning and do not evaluate deployment in high-stakes application domains.
As with model distillation methods more generally, improvements in model
training may have downstream uses beyond those evaluated in this work.

\section*{AI Use Statement}

Generative AI tools were used to assist with drafting and editing manuscript
text and LaTeX presentation. All AI-assisted text and experimental
artifacts were reviewed by the authors. The authors take responsibility for
the final content of the paper, including text, claims, and artifacts produced
with the assistance of generative AI.

\clearpage

\bibliography{iclr2027_conference}
\bibliographystyle{iclr2027_conference}

\clearpage

\appendix
\renewcommand{\contentsname}{Appendix Contents}
\tableofcontents
\addtocontents{toc}{\protect\setcounter{tocdepth}{2}}
\clearpage

\section{Experimental Setup and Diagnostic Definitions}
\label{app:experimental_details}

This appendix provides the full experimental setup used throughout our
initialization and self-distillation analyses. Unless otherwise specified,
all controlled comparisons use the same training data, example ordering,
optimization setup, and evaluation protocol.

\subsection{Models and SFT Initialization}
\label{app:sft_setup}

We use Qwen/Qwen3-1.7B, Qwen/Qwen3-4B, and Qwen/Qwen3-8B
~\citep{yang2025qwen3}. We generally follow the experimental setup of \cite{zhao2026selfdistilled}. SFT warm-up runs are trained for
\{100, 500\} steps, with checkpoints saved at every 1/5 of the total
training steps.

Training uses LoRA with rank 64 and scale 128 on the attention and MLP
projections, learning rate
\{$2\times10^{-6}$, $5\times10^{-6}$\}, effective batch size 32,
bfloat16, and maximum sequence length 16,000.

These intermediate SFT checkpoints serve as pre-OPSD parents for
subsequent self-distillation experiments, allowing us to compare
initializations obtained at different stages of supervised warm-up while
holding the downstream OPSD procedure fixed.

\subsection{Training Data}
\label{app:training_data}

Warm-up and OPSD use the train split of
\emph{siyanzhao/Openthoughts\_math\_30k\_opsd}, the dataset provided by
\citet{zhao2026selfdistilled}, which contains 29,434 mathematical
reasoning examples.

For SFT, we construct a seeded 99/1 train/evaluation split. For
controlled comparisons across different SFT initializations and
self-distillation settings with different forms of privileged
information, we use the same training subset and example order for SFT
and OPSD. Thus, differences across conditions arise from the
initialization or privileged-teacher configuration rather than from
changes in the underlying training examples.

\subsection{Privileged Teachers and OPSD Training}
\label{app:opsd_training}

Following the central construction of
\citet{zhao2026selfdistilled}, the fixed teacher and trainable student
begin from the same pre-OPSD parent. The student samples nonthinking
trajectories, while the teacher operates in thinking mode with access to
additional privileged context.

We consider three forms of teacher-side privileged information:
\textbf{Reference}, in which the teacher is given a worked solution;
\textbf{Answer}, in which the teacher is given only the target answer;
and \textbf{Hint}, in which the teacher is given a short directional
insight generated by the corresponding Qwen3 base model. The exact
teacher-side context construction is described in
Appendix~\ref{app:privileged-contexts}, and the hint-generation and
filtering procedure is described in Appendix~\ref{app:hint-filtering}.

Across these conditions, the underlying teacher--student construction
remains fixed. Only the form of privileged context provided to the
teacher and the corresponding prompt framing are changed.

The teacher is evaluated on the exact assistant-token prefixes sampled
by the student. In particular, teacher distributions are conditioned on
the realized student-generated prefix rather than on independently
sampled teacher trajectories.

The downstream OPSD training setup is held fixed across
initializations and privileged-teacher conditions. We train for 100
updates and save checkpoints every 25 steps. Training uses an effective
batch size of 32, learning rate $5\times10^{-6}$, LoRA rank 64 and
scale 128, and a 1,024-token completion cap. Student trajectories are
sampled with temperature 1.1, top-$p=0.95$, and top-$k=20$.

This setup inherits the on-policy, fixed-teacher, full-vocabulary
distillation design and the main training hyperparameters of
\citet{zhao2026selfdistilled}. Unless otherwise specified, all
comparisons use the same downstream OPSD training configuration.

\paragraph{Privileged teacher context implementation.}
\label{app:privileged-contexts}
Across all OPSD variants, the student sees only the problem and generates in nonthinking mode, while the teacher scores the same student-generated trajectory in thinking mode with additional privileged context. The student and teacher otherwise use the same problem framing and final-answer instruction.

For \textbf{Reference}, the teacher receives the full worked solution. For \textbf{Answer}, it receives only the gold final answer and is instructed to reconstruct the reasoning independently. For \textbf{Hint}, it receives a short directional hint and is instructed to use it to guide its own derivation. These variants share the same training and data-collation pipeline and differ only in the privileged text provided to the teacher.

\paragraph{Hint generation and filtering.}
\label{app:hint-filtering}
Hints are generated offline by the corresponding Qwen3 base model rather than by an external teacher model. Given the problem and its reference solution, the model is prompted to produce a one--two sentence hint identifying the key insight, theorem, substitution, or intermediate step, without providing a complete derivation or the final answer.

Before training, we check that every hint is nonempty and correctly aligned with the training subset. We also remove leading formatting artifacts such as \texttt{Hint:} when doing so leaves the hint content intact, and discard generations that terminate inside a Qwen3 thinking block. Finally, we audit hints for accidental answer leakage using explicit \verb|\boxed| markers and boundary-matched occurrences of the gold answer. Because this heuristic can produce false positives, leakage is recorded for analysis rather than used as an automatic exclusion criterion. The processed hints are then stored and reused unchanged throughout training.

\subsection{Evaluation Protocol}
\label{app:evaluation}

We evaluate on the pooled AIME 2024 and AIME 2025 benchmarks. The
evaluation set contains all 30 problems from the AIME 2024 train split
(\texttt{HuggingFaceH4/aime\_2024}) and all 30 problems from the AIME
2025 train split (\texttt{yentinglin/aime\_2025}), for a total of
$N=60$ problems.

For each problem, we draw $K=8$ nonthinking samples at temperature 1.0
and top-$p=0.8$, with a maximum generation length of 30,000 tokens.

For each generated response, we extract the last well-formed, potentially
nested boxed answer and grade mathematical equivalence using
\emph{math\_verify}. When parsing fails, we fall back to normalized
exact matching.

Let $i\in\{1,\ldots,N\}$ index problems and
$k\in\{1,\ldots,K\}$ index sampled generations. Let
$b^S_{ik}\in\{0,1\}$ indicate whether student generation $k$ for
problem $i$ is correct. We define the problem-level student success
rate as
\begin{equation}
a_i^S
=
\frac{1}{K}\sum_{k=1}^{K} b^S_{ik}.
\label{eq:problem-success-rate}
\end{equation}

We report
\begin{equation}
\operatorname{avg@}K(S)
=
\frac{1}{N}\sum_{i=1}^{N} a_i^S,
\qquad
\operatorname{pass@}K(S)
=
\frac{1}{N}\sum_{i=1}^{N}
\mathbf{1}\!\left[a_i^S>0\right].
\label{eq:parent-metrics-app}
\end{equation}

Throughout the main experiments, $K=8$, so these quantities are reported
as $\operatorname{avg@}8$ and $\operatorname{pass@}8$.

Our evaluation protocol differs from the thinking-mode, 12-sample
evaluation reported by \citet{zhao2026selfdistilled}. In particular,
we use nonthinking generation and eight samples per problem.
Consequently, absolute results from the two studies are not directly
comparable under an identical evaluation protocol.

\subsection{Evaluation Mode and Thinking-Student Evaluation}
\label{app:nonthinking_setup}

We use Qwen3 in \emph{non-thinking} mode throughout the main SFT, OPSD, and evaluation pipeline. This provides a more sensitive setting for measuring warm-up effects, since thinking-mode models are already substantially stronger and leave less headroom for short SFT warm-ups. It also keeps the student’s inference regime consistent across training and evaluation.

Our OPSD configuration follows the finding from the original OPSD paper \citep{zhao2026selfdistilled} that using a non-thinking student with a thinking teacher performs better than enabling thinking for the student. We adopt this student--teacher setting, but evaluate the resulting checkpoints in non-thinking mode for consistency with SFT and OPSD training, rather than switching to thinking-mode evaluation as in the original OPSD setup from \citep{zhao2026selfdistilled}. The privileged teacher therefore remains in thinking mode, as described in Section~\ref{app:opsd_training}.

We additionally test an alternative in which the OPSD student trains and is evaluated in thinking mode. Results are shown in Table~\ref{tab:thinkS_results}. Note that these results use Vanilla SFT rather than our proposed LD-SFT.

\begin{table}[t]
    \centering
    \caption{Thinking-student OPSD evaluated in thinking mode at Avg@8.}
    \label{tab:thinkS_results}
    \begin{tabular}{lccc}
        \toprule
        \textbf{Stage} & \textbf{AIME24 Avg@8} & \textbf{AIME25 Avg@8} & \textbf{Pooled Avg@8} \\
        \midrule
        Qwen3-4B base    & 71.25 & 62.92 & 67.08 \\
        SFT parent ck100 & 62.50 & 55.42 & 58.96 \\
        OPSD 25          & 53.75 & 48.75 & 51.25 \\
        OPSD 50          & 55.00 & 52.50 & 53.75 \\
        OPSD 75          & 55.42 & 52.08 & 53.75 \\
        OPSD 100         & 57.50 & 50.42 & 53.96 \\
        \bottomrule
    \end{tabular}
\end{table}

All thinking-mode OPSD checkpoints underperform the SFT parent on both AIME24 and AIME25, further supporting our use of a non-thinking student in the main experiments.

\subsection{Checkpoint Selection and Downstream Quantities}
\label{app:checkpoint_selection}

For each pre-OPSD initialization, we evaluate the downstream
OPSD checkpoints saved at steps 25, 50, 75, and 100.

We consider both the best-performing OPSD checkpoint and performance
averaged across the saved OPSD checkpoints. For an evaluation metric
$m$, the improvement of checkpoint $c$ relative to its corresponding
pre-OPSD parent $S_0$ is
\begin{equation}
\Delta m_c
=
m(S_c)-m(S_0),
\label{eq:opsd-gain}
\end{equation}
where $S_c$ denotes the student after OPSD checkpoint $c$.

Accordingly, we report both absolute post-OPSD performance and the
gain relative to the corresponding pre-OPSD initialization. In the
main text, these quantities are primarily reported using
$\operatorname{avg@}8$.

\subsection{Teacher--Student Diagnostic Details}
\label{app:teacher-student-diagnostics}

This appendix provides the full definitions and measurement procedures for
the teacher--student diagnostics introduced in
Section~\ref{subsec:diagnostics}. These diagnostics characterize each
pre-OPSD student and its corresponding privileged teacher at both the
problem level and the token level.

\subsubsection{Problem-Level Complementarity}
\label{app:problem-level-complementarity}

We measure two complementary aspects of the teacher's problem-level behavior
on 60 problems from the OPSD training corpus, using eight student and eight
teacher generations per problem. The student uses non-thinking sampling with
top-$p=0.8$, whereas the privileged thinking teacher uses top-$p=0.95$; both
use temperature $1.0$ and a 16,384-token generation cap.

For teacher rung $r$, let $a_i^{T_r}$ denote its success rate on problem $i$
over the eight teacher generations, and let $a_i^S$ denote the corresponding
student success rate. We define
\begin{align}
A_r
&=
\frac{1}{N}\sum_{i=1}^N
\left(a_i^{T_r}-a_i^S\right),
&& \text{(teacher advantage)}
\label{eq:teacher-advantage}
\\
R_r
&=
\sum_{i=1}^N w_i a_i^{T_r},
\qquad
w_i
=
\frac{1-a_i^S}
{\sum_{j=1}^N (1-a_j^S)},
&& \text{(teacher recovery)}.
\label{eq:teacher-recovery}
\end{align}

Teacher advantage measures the teacher's average performance improvement over
the paired student. Teacher recovery instead emphasizes problems on which the
student is weak: problems with lower student success rates receive larger
weight. Thus, the two metrics capture complementary notions of
teacher--student compatibility---whether the teacher is stronger than the
student on average, and whether its strength is concentrated where the student
has the most room to improve.

These quantities are computed on the OPSD training corpus and are therefore
training-corpus diagnostics rather than held-out benchmark scores. We report a
metric as undefined when its denominator is zero.

\subsubsection{Token-Level Compatibility}
\label{app:token-level-compatibility}

Problem-level success does not reveal whether the teacher's token-level
supervision is reachable from the student's current policy. We therefore
measure teacher--student distributional divergence directly on
student-generated trajectories.

For student checkpoint $c$ and teacher configuration $r$, we sample
\[
y \sim S_c(\cdot \mid x)
\]
and evaluate both models at every assistant-token position using the same
realized student prefix $y_{<t}$. Only the teacher receives privileged context
$z_r$. Specifically,
\[
p_t^T
=
p_{T_{c,r}}(\cdot\mid x,z_r,y_{<t}),
\qquad
p_t^S
=
p_{S_c}(\cdot\mid x,y_{<t}).
\]

At metric temperature $1.0$, we compute full-vocabulary reverse KL divergence
and Jensen--Shannon divergence. The pooled reverse KL is
\begin{align}
\overline{\mathrm{KL}}(S\Vert T)
&=
\frac{1}{M}\sum_{(x,y,t)}
D_{\mathrm{KL}}\!\left(p_t^S\Vert p_t^T\right)
\notag\\
&=
\frac{1}{M}\sum_{(x,y,t)}
\sum_{v\in\mathcal{V}}
p_t^S(v)
\log
\frac{p_t^S(v)}{p_t^T(v)},
\label{eq:reverse-kl}
\end{align}
where $\mathcal{V}$ denotes the full vocabulary.

We additionally compute the pooled Jensen--Shannon divergence
\begin{align}
\overline{\mathrm{JSD}}
&=
\frac{1}{M}\sum_{(x,y,t)} J_t,
\notag\\
J_t
&=
\frac{1}{2}
D_{\mathrm{KL}}\!\left(p_t^T\Vert m_t\right)
+
\frac{1}{2}
D_{\mathrm{KL}}\!\left(p_t^S\Vert m_t\right),
\notag\\
m_t
&=
\frac{1}{2}\left(p_t^T+p_t^S\right).
\label{eq:token-jsd}
\end{align}

Here $M$ is the total number of evaluated assistant tokens. The reported
statistics therefore pool tokens across sequences rather than first averaging
within each sequence. Unless otherwise specified, all distributions are
evaluated over the full vocabulary $\mathcal{V}$ using natural logarithms.

The reverse KL
$D_{\mathrm{KL}}(p_t^S\Vert p_t^T)$ is particularly sensitive to positions
where the student assigns substantial probability to tokens that the teacher
considers unlikely. Because reverse KL is unbounded, however, its pooled mean
can be dominated by a small number of high-disagreement positions.

We therefore report Jensen--Shannon divergence alongside reverse KL. JSD is
bounded and symmetric and thus provides a complementary measure of overall
distributional mismatch. Comparing the two helps distinguish broad
teacher--student disagreement from sparse, high-magnitude mismatches.

\section{Detailed Selection Results}
\label{app:selection}

\subsection{Correlation Analysis}
\label{app:correlation}

To characterize which properties of the pre-OPSD student--teacher
pair are associated with downstream OPSD performance, we compute
correlation statistics separately for the Reference, Answer, and Hint
privileged-teacher conditions.

For each model size and diagnostic metric, we report both the Pearson
correlation coefficient $r$, which measures linear association, and the
Spearman rank correlation coefficient $\rho$, which measures monotonic
association, with two types of downstream quantities: the absolute
post-OPSD performance (\textit{OPSD avg@8}) and the improvement
relative to the corresponding pre-OPSD parent
(\textit{OPSD gain}, or $\Delta$ \textit{OPSD avg@8}). We consider both
the best-performing OPSD checkpoint and performance averaged across
the saved OPSD checkpoints.

To summarize trends across the three privileged-teacher conditions, for
each matched model-size, diagnostic-metric, and downstream-target
combination, we additionally average the condition-specific correlation
coefficients:
\begin{equation}
\bar{r}
=
\frac{1}{k}\sum_{j=1}^{k} r_j,
\qquad
\bar{\rho}
=
\frac{1}{k}\sum_{j=1}^{k} \rho_j,
\label{eq:avg-correlations}
\end{equation}
where $k=3$ when the statistic is available for Reference, Answer, and
Hint.

\subsection{Underfitting Settings}

We first consider a deliberately short SFT warm-up consisting of 100 optimization steps with learning rate \(5\times10^{-6}\). This regime is intended to capture an \emph{underfitting} setting in which the student has only partially adapted to the supervised data. We report correlations between candidate selection statistics and both the resulting OPSD performance and the gain over the corresponding SFT initialization. For each quantity, we report Pearson correlation \(r\) and Spearman rank correlation \(\rho\).

\begin{table}[htbp]
\centering
\vspace{5pt}
\caption{OPSD$_{reference}$ Correlation Metrics for SFT Performance}
\label{tab:app-ref-sft}
\resizebox{\textwidth}{!}{
\begin{tabular}{llcccc}
\hline
\textbf{Model} & \textbf{Metric}
& \textbf{Best OPSD $r/\rho$}
& \textbf{Avg OPSD $r/\rho$}
& \textbf{Best gain $r/\rho$}
& \textbf{Avg gain $r/\rho$} \\
\hline

\multirow{2}{*}{Qwen3-1.7B}
& SFT Average@8
& $-0.580 / -0.100$
& $-0.429 / -0.100$
& $-0.989 / -0.900$
& $-0.997 / -1.000$ \\

& SFT Pass@8
& $-0.474 / -0.200$
& $-0.314 / -0.200$
& $-0.958 / -0.800$
& $-0.976 / -0.900$ \\
\hline

\multirow{2}{*}{Qwen3-4B}
& SFT Average@8
& $+0.946 / +0.600$
& $+0.975 / +0.600$
& $-0.705 / -0.900$
& $-0.581 / -0.900$ \\

& SFT Pass@8
& $+0.998 / +0.975$
& $+0.984 / +0.975$
& $-0.383 / -0.564$
& $-0.236 / -0.564$ \\
\hline

\multirow{2}{*}{Qwen3-8B}
& SFT Average@8
& $-0.311 / -0.359$
& $+0.776 / +0.700$
& $-0.999 / -1.000$
& $-0.925 / -0.900$ \\

& SFT Pass@8
& $-0.397 / -0.763$
& $+0.803 / +0.667$
& $-0.995 / -0.821$
& $-0.897 / -0.718$ \\
\hline

\end{tabular}}
\end{table}

\begin{table}[htbp]
\centering
\vspace{5pt}
\caption{OPSD$_{reference}$ Correlation Metrics for Teacher Performance}
\label{tab:app-ref-teacher}
\resizebox{\textwidth}{!}{
\begin{tabular}{llcccc}
\hline
\textbf{Model} & \textbf{Metric}
& \textbf{Best OPSD $r/\rho$}
& \textbf{Avg OPSD $r/\rho$}
& \textbf{Best gain $r/\rho$}
& \textbf{Avg gain $r/\rho$} \\
\hline

\multirow{3}{*}{Qwen3-1.7B}
& Teacher Average@8
& $-0.697 / -0.667$
& $-0.582 / -0.667$
& $-0.994 / -0.821$
& $-0.992 / -0.718$ \\

& Teacher advantage
& $+0.668 / +0.300$
& $+0.506 / +0.300$
& $+0.992 / +1.000$
& $+0.989 / +0.900$ \\

& Teacher recovery
& $+0.524 / +0.100$
& $+0.323 / +0.100$
& $+0.931 / +0.900$
& $+0.937 / +1.000$ \\
\hline

\multirow{3}{*}{Qwen3-4B}
& Teacher Average@8
& $+0.279 / -0.154$
& $+0.317 / -0.154$
& $-0.642 / -0.667$
& $-0.719 / -0.667$ \\

& Teacher advantage
& $-0.687 / -1.000$
& $-0.754 / -1.000$
& $+0.743 / +0.500$
& $+0.604 / +0.500$ \\

& Teacher recovery
& $-0.639 / -1.000$
& $-0.683 / -1.000$
& $+0.485 / +0.500$
& $+0.319 / +0.500$ \\
\hline

\multirow{3}{*}{Qwen3-8B}
& Teacher Average@8
& $-0.323 / -0.289$
& $+0.868 / +0.821$
& $-0.937 / -0.975$
& $-0.780 / -0.872$ \\

& Teacher advantage
& $+0.016 / +0.103$
& $-0.456 / -0.600$
& $+0.898 / +0.900$
& $+0.996 / +1.000$ \\

& Teacher recovery
& $+0.258 / +0.103$
& $-0.509 / -0.600$
& $+0.843 / +0.900$
& $+0.869 / +1.000$ \\
\hline

\end{tabular}}
\end{table}

\begin{table}[htbp]
\centering
\vspace{5pt}
\caption{OPSD$_{reference}$ Correlation Metrics for Student--Teacher Divergence and Agreement}
\label{tab:app-ref-div}
\resizebox{\textwidth}{!}{
\begin{tabular}{llcccc}
\hline
\textbf{Model} & \textbf{Metric}
& \textbf{Best OPSD $r/\rho$}
& \textbf{Avg OPSD $r/\rho$}
& \textbf{Best gain $r/\rho$}
& \textbf{Avg gain $r/\rho$} \\
\hline

\multirow{2}{*}{Qwen3-1.7B}
& JSD divergence
& $-0.706 / -0.300$
& $-0.573 / -0.300$
& $-0.999 / -1.000$
& $-0.995 / -0.900$ \\

& KL(S$\parallel$T)
& $-0.710 / -0.400$
& $-0.579 / -0.400$
& $-0.999 / -0.900$
& $-0.995 / -0.800$ \\
\hline

\multirow{2}{*}{Qwen3-4B}
& JSD divergence
& $+0.741 / +1.000$
& $+0.813 / +1.000$
& $-0.884 / -0.500$
& $-0.777 / -0.500$ \\

& KL(S$\parallel$T)
& $+0.477 / +0.900$
& $+0.572 / +0.900$
& $-0.885 / -0.600$
& $-0.799 / -0.600$ \\
\hline

\multirow{2}{*}{Qwen3-8B}
& JSD divergence
& $-0.105 / +0.051$
& $+0.648 / +0.800$
& $-0.965 / -0.800$
& $-0.969 / -0.900$ \\

& KL(S$\parallel$T)
& $+0.511 / +0.462$
& $-0.011 / +0.500$
& $-0.553 / -0.600$
& $-0.827 / -0.800$ \\
\hline

\end{tabular}}
\end{table}

\begin{table}[htbp]
\centering
\vspace{5pt}
\caption{OPSD$_{answer}$ Correlation Metrics for SFT Performance}
\label{tab:app-ans-sft}
\resizebox{\textwidth}{!}{
\begin{tabular}{llcccc}
\hline
\textbf{Model} & \textbf{Metric}
& \textbf{Best OPSD $r/\rho$}
& \textbf{Avg OPSD $r/\rho$}
& \textbf{Best gain $r/\rho$}
& \textbf{Avg gain $r/\rho$} \\
\hline

\multirow{2}{*}{Qwen3-1.7B}
& SFT Average@8
& $-0.444 / -0.400$
& $-0.631 / -0.700$
& $-0.998 / -1.000$
& $-0.999 / -1.000$ \\

& SFT Pass@8
& $-0.380 / -0.300$
& $-0.569 / -0.500$
& $-0.981 / -0.900$
& $-0.984 / -0.900$ \\
\hline

\multirow{2}{*}{Qwen3-4B}
& SFT Average@8
& $+0.955 / +1.000$
& $+0.968 / +0.900$
& $-0.540 / -0.900$
& $-0.448 / -0.800$ \\

& SFT Pass@8
& $+0.995 / +0.667$
& $+0.988 / +0.667$
& $-0.183 / -0.564$
& $-0.081 / -0.718$ \\
\hline

\multirow{2}{*}{Qwen3-8B}
& SFT Average@8
& $-0.849 / -0.872$
& $+0.626 / +0.800$
& $-1.000 / -1.000$
& $-0.904 / -0.900$ \\

& SFT Pass@8
& $-0.783 / -0.658$
& $+0.655 / +0.410$
& $-0.989 / -0.821$
& $-0.879 / -0.718$ \\
\hline

\end{tabular}}
\end{table}

\begin{table}[htbp]
\centering
\vspace{5pt}
\caption{OPSD$_{answer}$ Correlation Metrics for Teacher Performance}
\label{tab:app-ans-teacher}
\resizebox{\textwidth}{!}{
\begin{tabular}{llcccc}
\hline
\textbf{Model} & \textbf{Metric}
& \textbf{Best OPSD $r/\rho$}
& \textbf{Avg OPSD $r/\rho$}
& \textbf{Best gain $r/\rho$}
& \textbf{Avg gain $r/\rho$} \\
\hline

\multirow{3}{*}{Qwen3-1.7B}
& Teacher Average@8
& $-0.402/-0.205$ & $-0.226/-0.359$ & $-0.749/-0.564$ & $-0.731/-0.564$\\

& Teacher advantage
& $+0.657 / +0.700$
& $+0.748 / +0.900$
& $+0.980 / +0.900$
& $+0.972 / +0.900$ \\

& Teacher recovery
& $+0.677 / +0.400$
& $+0.838 / +0.700$
& $+0.947 / +1.000$
& $+0.942 / +1.000$ \\
\hline

\multirow{3}{*}{Qwen3-4B}
& Teacher Average@8
& $+0.681/+0.821$ & $+0.669/+0.667$ & $-0.224/-0.564$ & $-0.202/-0.410$ \\

& Teacher advantage
& $-0.594 / -0.600$
& $-0.616 / -0.500$
& $+0.728 / +0.700$
& $+0.700 / +0.900$ \\

& Teacher recovery
& $-0.234 / +0.200$
& $-0.259 / -0.100$
& $+0.311 / -0.100$
& $+0.247 / +0.000$ \\
\hline

\multirow{3}{*}{Qwen3-8B}
& Teacher Average@8
& $+0.775/+0.684$ & $-0.338/-0.026$ & $+0.899/+0.564$ & $+0.936/+0.667$ \\

& Teacher advantage
& $+0.937 / +0.975$
& $-0.315 / -0.600$
& $+0.941 / +0.900$
& $+0.995 / +1.000$ \\

& Teacher recovery
& $+0.939 / +0.975$
& $-0.448 / -0.600$
& $+0.966 / +0.900$
& $+0.955 / +1.000$ \\
\hline

\end{tabular}}
\end{table}

\begin{table}[htbp]
\centering
\vspace{5pt}
\caption{OPSD$_{answer}$ Correlation Metrics for Student--Teacher Divergence}
\label{tab:app-ans-div}
\resizebox{\textwidth}{!}{
\begin{tabular}{llcccc}
\hline
\textbf{Model} & \textbf{Metric}
& \textbf{Best OPSD $r/\rho$}
& \textbf{Avg OPSD $r/\rho$}
& \textbf{Best gain $r/\rho$}
& \textbf{Avg gain $r/\rho$} \\
\hline

\multirow{2}{*}{Qwen3-1.7B}
& JSD divergence
& $-0.474 / -0.700$
& $-0.631 / -0.900$
& $-0.993 / -0.900$
& $-0.992 / -0.900$ \\

& KL(S$\parallel$T)
& $-0.487 / -0.700$
& $-0.632 / -0.900$
& $-0.991 / -0.900$
& $-0.989 / -0.900$ \\
\hline

\multirow{2}{*}{Qwen3-4B}
& JSD divergence
& $+0.761 / +0.600$
& $+0.792 / +0.700$
& $-0.797 / -0.500$
& $-0.721 / -0.600$ \\

& KL(S$\parallel$T)
& $-0.510 / -0.400$
& $-0.474 / -0.300$
& $-0.484 / +0.000$
& $-0.535 / -0.100$ \\
\hline

\multirow{2}{*}{Qwen3-8B}
& JSD divergence
& $-0.942 / -0.975$
& $+0.511 / +0.700$
& $-0.974 / -0.800$
& $-0.929 / -0.900$ \\

& KL(S$\parallel$T)
& $+0.228 / +0.564$
& $-0.840 / -0.300$
& $+0.692 / +0.700$
& $+0.422 / +0.600$ \\
\hline

\end{tabular}}
\end{table}

\begin{table}[htbp]
\centering
\vspace{5pt}
\caption{OPSD$_{hint}$ Correlation Metrics for SFT Performance}
\label{tab:app-hint-sft}
\resizebox{\textwidth}{!}{
\begin{tabular}{llcccc}
\hline
\textbf{Model} & \textbf{Metric}
& \textbf{Best OPSD $r/\rho$}
& \textbf{Avg OPSD $r/\rho$}
& \textbf{Best gain $r/\rho$}
& \textbf{Avg gain $r/\rho$} \\
\hline

\multirow{2}{*}{Qwen3-1.7B}
& SFT Average@8
& $-0.884 / -0.700$
& $-0.721 / -0.500$
& $-0.998 / -0.900$
& $-0.996 / -0.900$ \\

& SFT Pass@8
& $-0.939 / -0.900$
& $-0.810 / -0.800$
& $-0.994 / -1.000$
& $-0.996 / -1.000$ \\
\hline

\multirow{2}{*}{Qwen3-4B}
& SFT Average@8
& $+0.963 / +0.900$
& $+0.965 / +0.900$
& $-0.712 / -0.800$
& $-0.717 / -0.800$ \\

& SFT Pass@8
& $+0.992 / +0.667$
& $+0.990 / +0.667$
& $-0.397 / -0.718$
& $-0.405 / -0.718$ \\
\hline

\multirow{2}{*}{Qwen3-8B}
& SFT Average@8
& $+0.788 / +0.700$
& $+0.664 / +0.900$
& $-1.000 / -1.000$
& $-0.878 / -0.900$ \\

& SFT Pass@8
& $+0.847 / +0.975$
& $+0.693 / +0.975$
& $-0.988 / -0.821$
& $-0.848 / -0.718$ \\
\hline

\end{tabular}}
\end{table}

\begin{table}[htbp]
\centering
\vspace{5pt}
\caption{OPSD$_{hint}$ Correlation Metrics for Teacher Performance}
\label{tab:app-hint-teacher}
\resizebox{\textwidth}{!}{
\begin{tabular}{llcccc}
\hline
\textbf{Model} & \textbf{Metric}
& \textbf{Best OPSD $r/\rho$}
& \textbf{Avg OPSD $r/\rho$}
& \textbf{Best gain $r/\rho$}
& \textbf{Avg gain $r/\rho$} \\
\hline

\multirow{3}{*}{Qwen3-1.7B}
& Teacher Average@8
& $-0.592 / -0.564$
& $-0.501 / -0.462$
& $-0.523 / -0.205$
& $-0.522 / -0.205$ \\

& Teacher advantage
& $+0.768 / +0.600$
& $+0.572 / +0.300$
& $+0.961 / +0.800$
& $+0.953 / +0.800$ \\

& Teacher recovery
& $+0.678 / +0.600$
& $+0.514 / +0.300$
& $+0.914 / +0.800$
& $+0.910 / +0.800$ \\
\hline

\multirow{3}{*}{Qwen3-4B}
& Teacher Average@8
& $+0.852 / +0.564$
& $+0.850 / +0.564$
& $-0.611 / -0.821$
& $-0.625 / -0.821$ \\

& Teacher advantage
& $-0.664 / -0.600$
& $-0.669 / -0.600$
& $+0.880 / +0.700$
& $+0.884 / +0.700$ \\

& Teacher recovery
& $-0.773 / -0.600$
& $-0.776 / -0.600$
& $+0.853 / +0.800$
& $+0.860 / +0.800$ \\
\hline

\multirow{3}{*}{Qwen3-8B}
& Teacher Average@8
& $+0.008 / +0.051$
& $-0.135 / -0.205$
& $+0.593 / +0.564$
& $+0.658 / +0.718$ \\

& Teacher advantage
& $-0.565 / -0.600$
& $-0.331 / -0.800$
& $+0.908 / +0.900$
& $+0.963 / +1.000$ \\

& Teacher recovery
& $-0.491 / -0.600$
& $-0.400 / -0.800$
& $+0.900 / +0.900$
& $+0.905 / +1.000$ \\
\hline

\end{tabular}}
\end{table}

\begin{table}[htbp]
\centering
\vspace{5pt}
\caption{OPSD$_{hint}$ Correlation Metrics for Student--Teacher Divergence and Agreement}
\label{tab:app-hint-div}
\resizebox{\textwidth}{!}{
\begin{tabular}{llcccc}
\hline
\textbf{Model} & \textbf{Metric}
& \textbf{Best OPSD $r/\rho$}
& \textbf{Avg OPSD $r/\rho$}
& \textbf{Best gain $r/\rho$}
& \textbf{Avg gain $r/\rho$} \\
\hline

\multirow{2}{*}{Qwen3-1.7B}
& JSD divergence
& $-0.842 / -0.600$
& $-0.638 / -0.300$
& $-0.986 / -0.800$
& $-0.978 / -0.800$ \\

& KL(S$\parallel$T)
& $-0.842 / -0.600$
& $-0.633 / -0.300$
& $-0.985 / -0.800$
& $-0.976 / -0.800$ \\
\hline

\multirow{2}{*}{Qwen3-4B}
& JSD divergence
& $+0.765 / +0.700$
& $+0.771 / +0.700$
& $-0.919 / -0.600$
& $-0.920 / -0.600$ \\

& KL(S$\parallel$T)
& $+0.586 / +0.600$
& $+0.594 / +0.600$
& $-0.958 / -0.700$
& $-0.958 / -0.700$ \\
\hline

\multirow{2}{*}{Qwen3-8B}
& JSD divergence
& $+0.683 / +0.500$
& $+0.594 / +0.600$
& $-0.990 / -0.800$
& $-0.905 / -0.900$ \\

& KL(S$\parallel$T)
& $+0.624 / +0.500$
& $+0.526 / +0.600$
& $-0.972 / -0.800$
& $-0.922 / -0.900$ \\
\hline

\end{tabular}}
\end{table}

Across privileged-information settings, the most consistent relationship is between the \emph{gain} from OPSD and measures of student--teacher mismatch. In particular, mean JSD is strongly negatively correlated with OPSD gain in several of the 100-step conditions. This pattern is especially clear for Qwen3-1.7B and Qwen3-8B. Intuitively, when the warm-start student remains far from the privileged teacher, subsequent distillation is less effective; conversely, warm-start checkpoints that already place the student closer to the teacher tend to realize larger gains from OPSD.

The relationship with absolute OPSD performance is less uniform across model sizes. For Qwen3-4B, stronger SFT performance is positively associated with stronger final OPSD performance, whereas this relationship is substantially weaker or changes sign for some Qwen3-1.7B and Qwen3-8B conditions. This distinction motivates separating checkpoint quality as measured by \emph{absolute performance} from checkpoint suitability for subsequent distillation as measured by \emph{OPSD gain}.

\subsection{Average Results Across Privileged-Information Settings}
To summarize the 100-step results, we additionally average each correlation across the reference, answer, and hint privileged-information settings.

\begin{table}[htbp]
\centering
\vspace{5pt}
\caption{Average Correlation Metrics for SFT Performance Across Different Privileged-Teacher Information Settings}
\label{tab:app-avg-sft}
\resizebox{\textwidth}{!}{
\begin{tabular}{llcccc}
\hline
\textbf{Model} & \textbf{Metric}
& \textbf{Best OPSD $r/\rho$}
& \textbf{Avg OPSD $r/\rho$}
& \textbf{Best gain $r/\rho$}
& \textbf{Avg gain $r/\rho$} \\
\hline

\multirow{2}{*}{Qwen3-1.7B}
& SFT Average@8
& $-0.636 / -0.400$
& $-0.594 / -0.433$
& $-0.995 / -0.933$
& $-0.997 / -0.967$ \\

& SFT Pass@8
& $-0.598 / -0.467$
& $-0.564 / -0.500$
& $-0.978 / -0.900$
& $-0.985 / -0.933$ \\
\hline

\multirow{2}{*}{Qwen3-4B}
& SFT Average@8
& $+0.955 / +0.833$
& $+0.969 / +0.800$
& $-0.652 / -0.867$
& $-0.582 / -0.833$ \\

& SFT Pass@8
& $+0.995 / +0.770$
& $+0.987 / +0.770$
& $-0.321 / -0.615$
& $-0.241 / -0.667$ \\
\hline

\multirow{2}{*}{Qwen3-8B}
& SFT Average@8
& $-0.124 / -0.177$
& $+0.689 / +0.800$
& $-1.000 / -1.000$
& $-0.902 / -0.900$ \\

& SFT Pass@8
& $-0.111 / -0.149$
& $+0.717 / +0.684$
& $-0.991 / -0.821$
& $-0.875 / -0.718$ \\
\hline

\end{tabular}}
\end{table}

\begin{table}[htbp]
\centering
\vspace{5pt}
\caption{Average Correlation Metrics for Privileged-Teacher Performance Across Different Information Settings}
\label{tab:app-avg-teacher}

\resizebox{\textwidth}{!}{%
\begin{tabular}{llcccc}
\hline
\textbf{Model} & \textbf{Metric}
& \textbf{Best OPSD $r/\rho$}
& \textbf{Avg OPSD $r/\rho$}
& \textbf{Best gain $r/\rho$}
& \textbf{Avg gain $r/\rho$} \\
\hline

\multirow{3}{*}{Qwen3-1.7B}
& Teacher Average@8
& $-0.564/-0.479$
& $-0.437/-0.496$
& $-0.755/-0.530$
&$-0.748/-0.496$ \\

& Teacher advantage
& $+0.698/+0.533$
& $+0.609/+0.500$
& $+0.978/+0.900$
& $+0.971/+0.867$ \\

& Teacher recovery
& $+0.626/+0.367$
& $+0.558/+0.367$
& $+0.931/+0.900$
& $+0.930/+0.933$ \\
\hline

\multirow{3}{*}{Qwen3-4B}
& Teacher Average@8
& $+0.605/+0.410$
& $+0.613/+0.359$
&  $-0.493/-0.684$
& $-0.516/-0.633$ \\

& Teacher advantage
& $-0.648/-0.733$
& $-0.680/-0.700$
& $+0.784/+0.633$
& $+0.729/+0.700$ \\

& Teacher recovery
& $-0.549/-0.467$
& $-0.573/-0.567$
& $+0.550/+0.400$
& $+0.475/+0.433$ \\
\hline

\multirow{3}{*}{Qwen3-8B}
& Teacher Average@8
& $+0.154/+0.149$
& $+0.131/+0.196$
& $+0.184/+0.051$
& $+0.270/+0.171$ \\

& Teacher advantage
& $+0.129/+0.159$
& $-0.367/-0.667$
& $+0.916/+0.900$
& $+0.985/+1.000$ \\

& Teacher recovery
& $+0.235/+0.159$
& $-0.452/-0.667$
& $+0.903/+0.900$
& $+0.910/+1.000$ \\
\hline

\end{tabular}%
}
\end{table}
\begin{table}[htbp]
\centering
\vspace{5pt}
\caption{Average Correlation Metrics for Student--Privileged-Teacher Divergence and Agreement Across Different Information Settings}
\label{tab:app-avg-div}
\resizebox{\textwidth}{!}{
\begin{tabular}{llcccc}
\hline
\textbf{Model} & \textbf{Metric}
& \textbf{Best OPSD $r/\rho$}
& \textbf{Avg OPSD $r/\rho$}
& \textbf{Best gain $r/\rho$}
& \textbf{Avg gain $r/\rho$} \\
\hline

\multirow{2}{*}{Qwen3-1.7B}
& JSD divergence
& $-0.674 / -0.533$
& $-0.614 / -0.500$
& $-0.993 / -0.900$
& $-0.988 / -0.867$ \\

& KL(S$\parallel$T)
& $-0.680 / -0.567$
& $-0.615 / -0.533$
& $-0.992 / -0.867$
& $-0.987 / -0.833$ \\
\hline

\multirow{2}{*}{Qwen3-4B}
& JSD divergence
& $+0.756 / +0.767$
& $+0.792 / +0.800$
& $-0.867 / -0.533$
& $-0.806 / -0.567$ \\

& KL(S$\parallel$T)
& $+0.184 / +0.367$
& $+0.231 / +0.400$
& $-0.776 / -0.433$
& $-0.764 / -0.467$ \\
\hline

\multirow{2}{*}{Qwen3-8B}
& JSD divergence
& $-0.121 / -0.141$
& $+0.584 / +0.700$
& $-0.976 / -0.800$
& $-0.934 / -0.900$ \\

& KL(S$\parallel$T)
& $+0.454 / +0.509$
& $-0.108 / +0.267$
& $-0.278 / -0.233$
& $-0.442 / -0.367$ \\
\hline

\end{tabular}}
\end{table}

The averaged results reinforce the distinction between predicting \emph{final OPSD performance} and predicting \emph{OPSD gain}. For Qwen3-4B, SFT performance is a strong predictor of final OPSD performance, but it is negatively correlated with OPSD gain. By contrast, teacher-advantage and teacher-recovery statistics are generally positively associated with gain. Student--teacher JSD exhibits an especially strong negative association with gain for Qwen3-1.7B and Qwen3-8B.

\subsection{Overfitting Settings}

We next test whether the same selection signals remain informative after substantially longer supervised warm-up. We train for 500 SFT steps using learning rates \(2\times10^{-6}\) and \(5\times10^{-6}\). Relative to the 100-step setting, these configurations move the student further toward the SFT objective and therefore serve as potential \emph{overfitting} regimes for the purposes of warm-start selection.

\begin{table}[htbp]
\centering
\vspace{5pt}
\caption{OPSD$_{reference}$ (500 steps, lr=$2\times10^{-6}$) Correlation Metrics for SFT Performance}
\label{tab:app-ref500lr2-sft}
\resizebox{\textwidth}{!}{
\begin{tabular}{llcccc}
\hline
\textbf{Model} & \textbf{Metric}
& \textbf{Best OPSD $r/\rho$}
& \textbf{Avg OPSD $r/\rho$}
& \textbf{Best gain $r/\rho$}
& \textbf{Avg gain $r/\rho$} \\
\hline

\multirow{2}{*}{Qwen3-4B}
& SFT Average@8
& $+0.663 / +0.658$ & $+0.702 / +0.658$ & $-0.860 / -0.821$ & $-0.919 / -0.975$ \\

& SFT Pass@8
& $+0.727 / +0.649$ & $+0.226 / +0.081$ & $+0.118 / +0.369$ & $-0.251 / -0.369$ \\
\hline

\multirow{2}{*}{Qwen3-8B}
& SFT Average@8
& $-0.746 / -0.700$ & $-0.916 / -0.100$ & $-0.998 / -0.900$ & $-0.999 / -1.000$ \\

& SFT Pass@8
& $-0.519 / -0.783$ & $+0.188 / +0.224$ & $-0.169 / -0.783$ & $-0.101 / -0.447$ \\
\hline

\end{tabular}}
\end{table}

\begin{table}[htbp]
\centering
\vspace{5pt}
\caption{OPSD$_{reference}$ (500 steps, lr=$2\times10^{-6}$) Correlation Metrics for Teacher Performance}
\label{tab:app-ref500lr2-teacher}
\resizebox{\textwidth}{!}{
\begin{tabular}{llcccc}
\hline
\textbf{Model} & \textbf{Metric}
& \textbf{Best OPSD $r/\rho$}
& \textbf{Avg OPSD $r/\rho$}
& \textbf{Best gain $r/\rho$}
& \textbf{Avg gain $r/\rho$} \\
\hline

\multirow{3}{*}{Qwen3-4B}
& Teacher Average@8
& $-0.037 / -0.103$ & $+0.347 / +0.205$ & $+0.057 / 0.000$ & $+0.275 / +0.300$ \\

& Teacher advantage
& $-0.214 / -0.564$ & $+0.303 / +0.051$ & $+0.001 / -0.200$ & $+0.314 / +0.500$ \\

& Teacher recovery
& $-0.210 / -0.103$ & $+0.072 / +0.205$ & $+0.214 / 0.000$ & $+0.396 / +0.300$ \\
\hline

\multirow{3}{*}{Qwen3-8B}
& Teacher Average@8
& $-0.110 / -0.100$ & $+0.466 / +0.500$ & $+0.377 / 0.000$ & $+0.427 / -0.100$ \\

& Teacher advantage
& $+0.564 / +0.300$ & $+0.874 / +0.600$ & $+0.907 / +0.400$ & $+0.924 / +0.300$ \\

& Teacher recovery
& $+0.432 / +0.300$ & $+0.787 / +0.600$ & $+0.821 / +0.400$ & $+0.844 / +0.300$ \\
\hline

\end{tabular}}
\end{table}

\begin{table}[htbp]
\centering
\vspace{5pt}
\caption{OPSD$_{reference}$ (500 steps, lr=$2\times10^{-6}$) Correlation Metrics for Student--Teacher Divergence and Agreement}
\label{tab:app-ref500lr2-div}
\resizebox{\textwidth}{!}{
\begin{tabular}{llcccc}
\hline
\textbf{Model} & \textbf{Metric}
& \textbf{Best OPSD $r/\rho$}
& \textbf{Avg OPSD $r/\rho$}
& \textbf{Best gain $r/\rho$}
& \textbf{Avg gain $r/\rho$} \\
\hline

\multirow{2}{*}{Qwen3-4B}
& JSD divergence
& $+0.637 / +0.616$ & $+0.404 / +0.462$ & $+0.093 / -0.100$ & $-0.117 / -0.400$ \\

& KL(S$\parallel$T)
& $+0.657 / +0.616$ & $+0.381 / +0.462$ & $+0.113 / -0.100$ & $-0.123 / -0.400$ \\
\hline

\multirow{2}{*}{Qwen3-8B}
& JSD divergence
& $-0.293 / -0.300$ & $-0.787 / -0.600$ & $-0.638 / -0.400$ & $-0.675 / -0.700$ \\

& KL(S$\parallel$T)
& $+0.502 / +0.600$ & $+0.185 / 0.000$ & $+0.426 / +0.500$ & $+0.391 / +0.100$ \\
\hline

\end{tabular}}
\end{table}

\begin{table}[htbp]
\centering
\vspace{5pt}
\caption{OPSD$_{reference}$ (500 steps, lr=$5\times10^{-6}$) Correlation Metrics for SFT Performance}
\label{tab:app-ref500lr5-sft}
\resizebox{\textwidth}{!}{
\begin{tabular}{llcccc}
\hline
\textbf{Model} & \textbf{Metric}
& \textbf{Best OPSD $r/\rho$}
& \textbf{Avg OPSD $r/\rho$}
& \textbf{Best gain $r/\rho$}
& \textbf{Avg gain $r/\rho$} \\
\hline

\multirow{2}{*}{Qwen3-4B}
& SFT Average@8
& $+0.447 / +0.700$ & $+0.490 / +0.308$ & $-0.673 / -0.600$ & $-0.869 / -1.000$ \\

& SFT Pass@8
& $+0.725 / +0.667$ & $+0.948 / +0.947$ & $+0.323 / +0.359$ & $+0.234 / -0.154$ \\
\hline

\multirow{2}{*}{Qwen3-8B}
& SFT Average@8
& $+0.541 / +0.395$ & $+0.502 / +0.051$ & $-0.557 / -0.564$ & $-0.600 / -0.872$ \\

& SFT Pass@8
& $+0.504 / +0.433$ & $+0.087 / 0.000$ & $+0.664 / +0.791$ & $+0.243 / +0.264$ \\
\hline

\end{tabular}}
\end{table}

\begin{table}[htbp]
\centering
\vspace{5pt}
\caption{OPSD$_{reference}$ (500 steps, lr=$5\times10^{-6}$) Correlation Metrics for Teacher Performance}
\label{tab:app-ref500lr5-teacher}
\resizebox{\textwidth}{!}{
\begin{tabular}{llcccc}
\hline
\textbf{Model} & \textbf{Metric}
& \textbf{Best OPSD $r/\rho$}
& \textbf{Avg OPSD $r/\rho$}
& \textbf{Best gain $r/\rho$}
& \textbf{Avg gain $r/\rho$} \\
\hline

\multirow{3}{*}{Qwen3-4B}
& Teacher Average@8
& $+0.835 / +0.667$ & $+0.827 / +0.947$ & $+0.526 / +0.359$ & $+0.289 / -0.154$ \\

& Teacher advantage
& $-0.072 / -0.564$ & $+0.243 / +0.105$ & $+0.681 / +0.564$ & $+0.952 / +0.872$ \\

& Teacher recovery
& $+0.529 / +0.200$ & $+0.511 / +0.564$ & $+0.849 / +0.900$ & $+0.742 / +0.500$ \\
\hline

\multirow{3}{*}{Qwen3-8B}
& Teacher Average@8
& $-0.777 / -0.526$ & $-0.182 / +0.154$ & $-0.565 / -0.872$ & $+0.028 / -0.205$ \\

& Teacher advantage
& $-0.498 / -0.553$ & $-0.280 / -0.103$ & $-0.391 / -0.359$ & $-0.160 / -0.205$ \\

& Teacher recovery
& $-0.539 / -0.667$ & $+0.153 / +0.200$ & $-0.559 / -0.300$ & $+0.115 / +0.400$ \\
\hline

\end{tabular}}
\end{table}

\begin{table}[htbp]
\centering
\vspace{5pt}
\caption{OPSD$_{reference}$ (500 steps, lr=$5\times10^{-6}$) Correlation Metrics for Student--Teacher Divergence and Agreement}
\label{tab:app-ref500lr5-div}
\resizebox{\textwidth}{!}{
\begin{tabular}{llcccc}
\hline
\textbf{Model} & \textbf{Metric}
& \textbf{Best OPSD $r/\rho$}
& \textbf{Avg OPSD $r/\rho$}
& \textbf{Best gain $r/\rho$}
& \textbf{Avg gain $r/\rho$} \\
\hline

\multirow{2}{*}{Qwen3-4B}
& JSD divergence
& $+0.925 / +0.900$ & $+0.794 / +0.872$ & $+0.495 / +0.300$ & $+0.154 / -0.500$ \\

& KL(S$\parallel$T)
& $+0.918 / +0.700$ & $+0.774 / +0.975$ & $+0.532 / +0.400$ & $+0.190 / -0.200$ \\
\hline

\multirow{2}{*}{Qwen3-8B}
& JSD divergence
& $+0.735 / +0.975$ & $+0.900 / +0.600$ & $-0.174 / -0.100$ & $-0.046 / -0.200$ \\

& KL(S$\parallel$T)
& $+0.694 / +0.975$ & $+0.890 / +0.600$ & $-0.230 / -0.100$ & $-0.069 / -0.200$ \\
\hline

\end{tabular}}
\end{table}

The longer-warm-up results show that the strong negative association between student--teacher divergence and OPSD gain is primarily a property of the underfit regime rather than a universal relationship. As the amount of SFT increases, this correlation weakens and can even reverse for Qwen3-4B. The effect is less abrupt for Qwen3-8B, but the magnitude of the negative correlation also decreases as warm-up becomes more aggressive. Thus, divergence is most useful as a selection signal while the student remains in the regime where additional supervised adaptation improves its compatibility with the privileged teacher.

\subsection{Comparison Across Different Privileged OPSD Settings}

We next compare the selection behavior across the reference, answer, and hint privileged-information settings. The goal is to determine whether the observed relationships are tied to one particular construction of privileged information or remain qualitatively similar across different privileged-teacher inputs.

\begin{figure}[t!]
\centering
\includegraphics[width=1\linewidth]{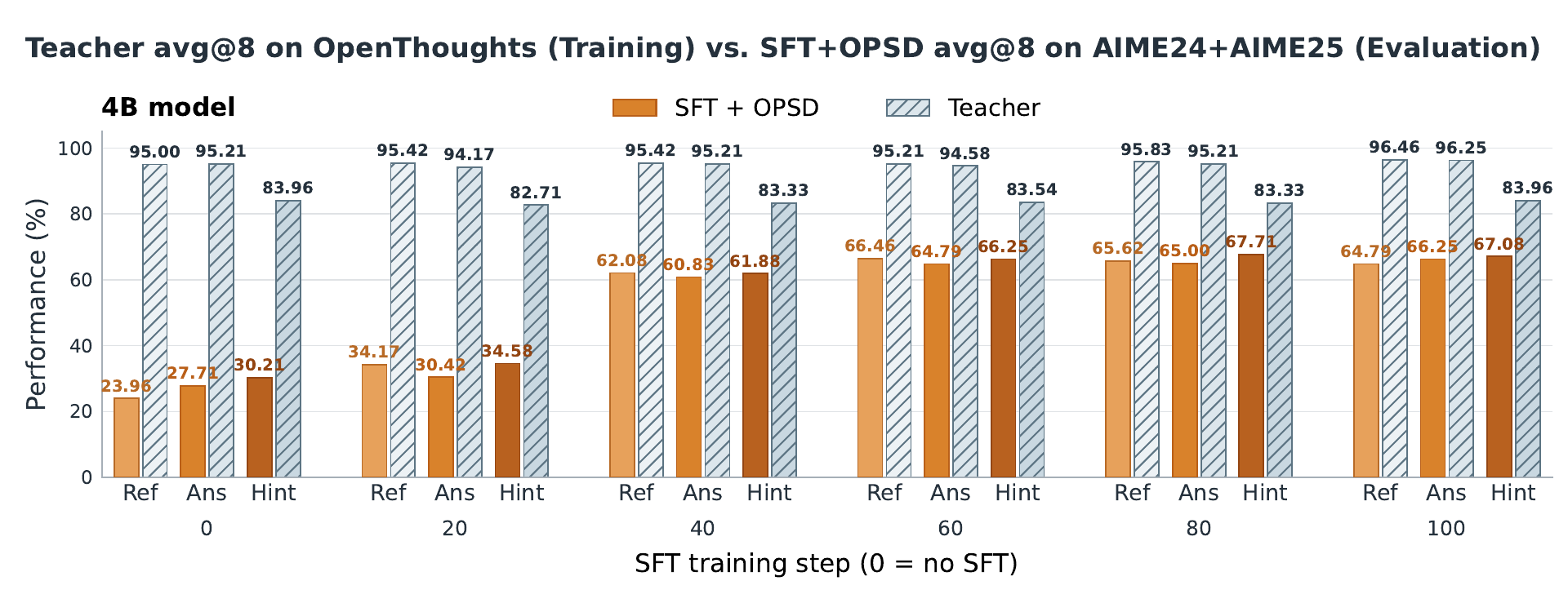}
\caption{Cross-setting comparison for Qwen3-4B. The figure summarizes the relationship between warm-start selection statistics and downstream OPSD outcomes across the reference, answer, and hint privileged-information settings.}
\label{fig:cross_rung_4b}
\end{figure}

\begin{figure}[t!]
\centering
\includegraphics[width=1\linewidth]{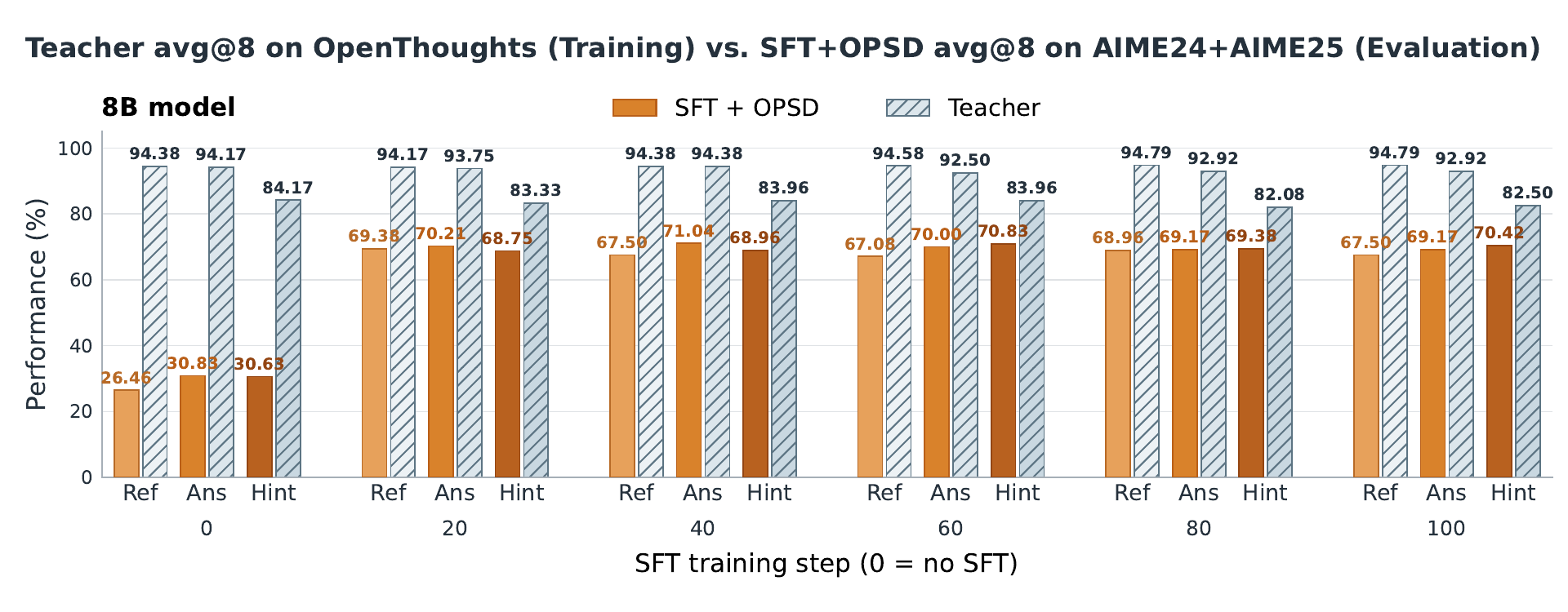}
\caption{Cross-setting comparison for Qwen3-8B. The figure summarizes the relationship between warm-start selection statistics and downstream OPSD outcomes across the reference, answer, and hint privileged-information settings.}
\label{fig:cross_rung_8b}
\end{figure}

\begin{table}[ht]
\centering
\caption{Pearson $r$: full-vocabulary Mean JSD vs.\ gain}
\label{tab:app-jsd-pearson}
\begin{tabular}{lrrrr}
\toprule
Regime & 4B Best gain & 4B Avg gain & 8B Best gain & 8B Avg gain \\
\midrule
100 steps, $5\times10^{-6}$ & -0.884 & -0.777 & -0.965 & -0.969 \\
500 steps, $2\times10^{-6}$ & +0.093 & -0.117 & -0.638 & -0.675 \\
500 steps, $5\times10^{-6}$ & +0.495 & +0.154 & -0.174 & -0.046 \\
\bottomrule
\end{tabular}
\end{table}

\begin{table}[ht]
\centering
\caption{Spearman $\rho$: full-vocabulary Mean JSD vs.\ gain}
\label{tab:app-jsd-spearman}
\begin{tabular}{lrrrr}
\toprule
Regime & 4B Best gain & 4B Avg gain & 8B Best gain & 8B Avg gain \\
\midrule
100 steps, $5\times10^{-6}$ & -0.500 & -0.500 & -0.800 & -0.900 \\
500 steps, $2\times10^{-6}$ & -0.100 & -0.400 & -0.400 & -0.700 \\
500 steps, $5\times10^{-6}$ & +0.300 & -0.500 & -0.100 & -0.200 \\
\bottomrule
\end{tabular}
\end{table}

For the 100-step warm-up, mean JSD is strongly negatively associated with gain for both Qwen3-4B and Qwen3-8B. This relationship weakens substantially after 500 SFT steps. For Qwen3-4B, the Pearson correlation even becomes positive under the more aggressive warm-up settings, while for Qwen3-8B it remains negative but approaches zero at learning rate \(5\times10^{-6}\). These results support using student--teacher divergence as a warm-start selection criterion specifically in the short, underfit warm-up regime considered in our main experiments, rather than treating it as a general-purpose predictor across arbitrary amounts of SFT.

\subsection{Robustness to Parent-Performance Coupling}
\label{app:shared_term}

Our main analysis relates properties of the pre-OPSD
teacher--student pair to downstream OPSD gain. Let
\[
S = \text{pre-OPSD performance}, \qquad
P = \text{post-OPSD performance},
\]
and define
\[
G = P - S.
\]
Because $S$ enters $G$ directly, correlations with $G$ can be amplified
when a diagnostic also covaries with parent performance. We therefore
perform robustness analyses in the 100-step SFT regime.

We use two controls. First, for the relationship between parent
performance $S$ and gain $G$, we estimate the two quantities from
disjoint evaluation samples: either disjoint generations
(\emph{generation split}) or disjoint evaluation problems
(\emph{problem split}). This removes shared evaluation noise.

Second, for a teacher--student diagnostic $X$, such as teacher advantage
or JSD, we analyze absolute post-OPSD performance $P$ while conditioning
on $S$, rather than controlling the constructed outcome $G = P - S$. We
report the partial correlation
\[
r(X, P \mid S),
\]
obtained by residualizing both $X$ and $P$ with respect to $S$.

Because each model--teacher ladder contains only five SFT checkpoints,
we also report exact Freedman--Lane permutation tests for per-ladder
partial correlations. Pooled regressions include model and teacher
fixed effects, allow parent-performance slopes to vary across model
sizes, and use CR1 cluster-robust standard errors clustered by parent
checkpoint.

Overall, the negative parent-performance--gain relationship persists
under independent evaluation. Teacher advantage retains a positive
parent-controlled association in eight of nine settings, although the
controlled relationship is weaker than the raw gain correlations.
Likewise, lower teacher--student JSD remains directionally associated
with stronger downstream OPSD performance in eight of nine settings,
with the clearest controlled signal for the reference-conditioned
teacher used to motivate LD-SFT.

\paragraph{Higher parent accuracy is associated with smaller OPSD gain.}
Because $G = P - S$, sampling noise in $S$ appears with a negative sign in
$G$. We therefore recompute the correlation using independent estimates
of the two quantities. Table~\ref{tab:parent_gain_split} shows that the
negative relationship remains under both generation-level and
problem-level splitting in every 100-step setting.

For Qwen3-8B with the reference-conditioned teacher, the raw correlation
is
\[
r(S, G) = -0.925.
\]
It remains $-0.916$ with disjoint generations and $-0.912$ with
disjoint problem subsets. For Qwen3-1.7B, raw correlations near $-1$
similarly remain approximately $-0.97$ to $-0.98$ after independent
estimation. Thus, shared evaluation noise alone does not explain the
relationship between stronger parents and smaller incremental OPSD
gains.

A smaller gain does not imply worse final performance. For example,
the slope of $P$ with respect to $S$ is positive for the 4B settings
(approximately $0.78$--$0.89$), so stronger parents can reach higher
final performance while receiving smaller OPSD gains.

\begin{table*}[t]
\centering
\small
\caption{
Independent-sample robustness of the relationship between parent
performance and OPSD gain in the 100-step SFT regime.
$S$ denotes parent avg@8 and $G = P - S$ denotes OPSD gain.
The generation-split column estimates $S$ and $G$ from disjoint
generation subsets, while the problem-split column uses disjoint
evaluation problems. The relationship remains negative across all
nine settings.
}
\label{tab:parent_gain_split}
\begin{tabular}{llrrrr}
\toprule
\textbf{Model}
& \textbf{Teacher}
& \textbf{Raw $r(S,G)$}
& \textbf{Generation split}
& \textbf{Problem split}
& \textbf{Slope $P \sim S$} \\
\midrule
1.7B & Reference & $-0.997$ & $-0.979$ & $-0.972$ & $-0.04$ \\
1.7B & Answer    & $-0.999$ & $-0.981$ & $-0.975$ & $-0.04$ \\
1.7B & Hint      & $-0.996$ & $-0.978$ & $-0.973$ & $-0.10$ \\
\midrule
4B   & Reference & $-0.581$ & $-0.538$ & $-0.519$ & $+0.86$ \\
4B   & Answer    & $-0.447$ & $-0.419$ & $-0.391$ & $+0.89$ \\
4B   & Hint      & $-0.717$ & $-0.683$ & $-0.660$ & $+0.78$ \\
\midrule
8B   & Reference & $-0.925$ & $-0.916$ & $-0.912$ & $+0.34$ \\
8B   & Answer    & $-0.904$ & $-0.898$ & $-0.893$ & $+0.27$ \\
8B   & Hint      & $-0.878$ & $-0.871$ & $-0.864$ & $+0.33$ \\
\bottomrule
\end{tabular}
\end{table*}

\paragraph{Teacher advantage remains informative after controlling for
parent performance.}
Raw correlations between teacher advantage and OPSD gain are positive
in all nine settings, ranging from $+0.604$ to $+0.996$. Because weaker
parents can leave more room for the privileged teacher to outperform
them, we instead test whether teacher advantage predicts absolute
post-OPSD performance after conditioning on $S$.

Table~\ref{tab:teacher_adv_control} shows that the partial correlation
remains positive in eight of nine settings. For Qwen3-8B, the partial
correlations are
\[
+0.978, \qquad +0.985, \qquad +0.826
\]
for the reference-, answer-, and hint-conditioned teachers,
respectively, with exact permutation $p$-values of $0.01$ and $0.02$
for the first two.

When all 100-step settings are pooled,
\[
\beta_{\mathrm{adv}} = +1.249,
\qquad
\mathrm{CR1\ SE} = 0.593,
\qquad
p = 0.054.
\]
Thus, larger teacher advantage remains positively associated with
post-OPSD performance after parent control, although $p = 0.054$ is just
above the conventional $0.05$ threshold. The controlled results
therefore suggest that the raw gain correlations overstate the
independent contribution of teacher advantage, while the diagnostic
still retains information beyond parent accuracy in most settings.

\begin{table*}[t]
\centering
\small
\caption{
Teacher advantage after controlling for parent performance in the
100-step SFT regime. $X$ denotes teacher advantage,
$S$ denotes pre-OPSD parent avg@8, $P$ denotes mean post-OPSD
performance, and $G = P - S$. The raw correlation $r(X,G)$ measures the
association with gain, while $r(X,P \mid S)$ measures the association
with absolute downstream performance after removing the linear effect
of parent accuracy. Permutation $p$-values correspond to the
parent-controlled partial correlation.
}
\label{tab:teacher_adv_control}
\begin{tabular}{llrrr}
\toprule
\textbf{Model}
& \textbf{Teacher}
& $r(X,G)$
& $r(X,P \mid S)$
& \textbf{Perm.\ $p$} \\
\midrule
1.7B & Reference & $+0.989$ & $+0.535$ & 0.44 \\
1.7B & Answer    & $+0.972$ & $+0.680$ & 0.34 \\
1.7B & Hint      & $+0.953$ & $-0.834$ & 0.19 \\
\midrule
4B   & Reference & $+0.603$ & $+0.278$ & 0.72 \\
4B   & Answer    & $+0.700$ & $+0.614$ & 0.38 \\
4B   & Hint      & $+0.884$ & $+0.741$ & 0.31 \\
\midrule
8B   & Reference & $+0.996$ & $+0.978$ & 0.01 \\
8B   & Answer    & $+0.994$ & $+0.985$ & 0.02 \\
8B   & Hint      & $+0.963$ & $+0.826$ & 0.12 \\
\bottomrule
\end{tabular}
\end{table*}

\paragraph{Lower JSD remains directionally associated with better
downstream OPSD performance.}
The raw correlation between teacher--student JSD and OPSD gain is
negative in all nine 100-step settings. Because JSD also varies strongly
with parent training stage, we examine its association with $P$ after
conditioning on parent performance.

Table~\ref{tab:jsd_control} shows that the partial correlation remains
negative in eight of nine settings. For Qwen3-4B, the controlled
correlations are
\[
-0.720, \qquad -0.846, \qquad -0.913,
\]
and for Qwen3-8B they are
\[
-0.799, \qquad -0.507, \qquad -0.491.
\]
The only sign reversal is for the Qwen3-1.7B hint-conditioned teacher;
the Qwen3-1.7B answer-conditioned result is close to zero
($-0.051$).

Pooling all teacher conditions gives
\[
\beta_{\mathrm{JSD}} = -13.585,
\qquad
\mathrm{CR1\ SE} = 7.782,
\qquad
p = 0.103.
\]
The negative coefficient is consistent with lower divergence being
associated with better downstream performance, but uncertainty remains
substantial. We therefore interpret this as a conditional association,
not evidence that divergence is independently causal.

\begin{table*}[t]
\centering
\small
\caption{
Teacher--student JSD after controlling for parent performance in the
100-step SFT regime. The raw JSD--gain relationship is negative in all
settings. After conditioning on parent avg@8, the partial correlation
remains negative in eight of nine settings. Because JSD also varies
strongly with parent training stage, these conditional estimates should
be interpreted as associations rather than causal effects.
}
\label{tab:jsd_control}
\begin{tabular}{llrrr}
\toprule
\textbf{Model}
& \textbf{Teacher}
& $r(\mathrm{JSD},G)$
& $r(\mathrm{JSD},P \mid S)$
& \textbf{Perm.\ $p$} \\
\midrule
1.7B & Reference & $-0.995$ & $-0.992$ & 0.01 \\
1.7B & Answer    & $-0.992$ & $-0.051$ & 0.96 \\
1.7B & Hint      & $-0.978$ & $+0.860$ & 0.15 \\
\midrule
4B   & Reference & $-0.776$ & $-0.720$ & 0.28 \\
4B   & Answer    & $-0.722$ & $-0.846$ & 0.23 \\
4B   & Hint      & $-0.920$ & $-0.913$ & 0.20 \\
\midrule
8B   & Reference & $-0.968$ & $-0.799$ & 0.21 \\
8B   & Answer    & $-0.930$ & $-0.507$ & 0.40 \\
8B   & Hint      & $-0.905$ & $-0.491$ & 0.40 \\
\bottomrule
\end{tabular}
\end{table*}

\paragraph{Reference-teacher divergence provides the clearest
parent-controlled low-divergence signal.}
The reference-conditioned teacher is particularly relevant because it
is the configuration used to motivate and evaluate LD-SFT. Its
parent-controlled JSD correlations are
\[
-0.992, \qquad -0.720, \qquad -0.799
\]
for Qwen3-1.7B, Qwen3-4B, and Qwen3-8B, respectively, giving a
consistent direction across model sizes.

Pooling the reference-conditioned runs while allowing
parent-performance slopes to vary by model gives
\[
\beta_{\mathrm{JSD}} = -22.096,
\qquad
\mathrm{CR1\ SE} = 9.468,
\qquad
p = 0.035.
\]
Thus, conditional on parent performance, larger JSD is associated with
lower post-OPSD performance, or equivalently, lower divergence with
better downstream performance. The $p = 0.035$ result provides stronger
evidence for a conditional association than the all-teacher pooled
analysis.

Table~\ref{tab:pooled_control} reports the pooled regressions. Because
teacher advantage and JSD have different scales, their coefficient
magnitudes are not directly comparable; the relevant directions are
positive for teacher advantage and negative for JSD.

\begin{table*}[t]
\centering
\small
\caption{
Pooled parent-controlled regressions for the 100-step SFT regime.
The dependent variable is mean post-OPSD performance $P$. Models
include model/teacher fixed effects where applicable and
model-specific parent-performance slopes. CR1 standard errors are
clustered by parent checkpoint. A positive coefficient indicates that
larger values of the diagnostic are associated with higher downstream
performance after parent control; a negative coefficient indicates
the reverse.
}
\label{tab:pooled_control}
\begin{tabular}{llrrrp{0.31\textwidth}}
\toprule
\textbf{Scope}
& \textbf{Predictor}
& $\boldsymbol{\beta_X}$
& \textbf{CR1 SE}
& $\boldsymbol{p}$
& \textbf{Interpretation} \\
\midrule
All teachers
& Teacher advantage
& $+1.249$
& 0.593
& 0.054
& Positive conditional association; suggestive pooled evidence.
\\[2pt]
All teachers
& JSD
& $-13.585$
& 7.782
& 0.103
& Negative direction, but substantial uncertainty after parent control.
\\[2pt]
Reference only
& JSD
& $-22.096$
& 9.468
& 0.035
& Negative conditional association with stronger statistical support.
\\
\bottomrule
\end{tabular}
\end{table*}

\paragraph{Connection to LD-SFT.}
These controls refine rather than eliminate the motivation for
divergence-aware initialization. The raw JSD--gain correlations are
partly coupled to parent performance, and the all-teacher controlled
estimate remains uncertain. However, in the reference-conditioned
100-step regime used by our method, the low-divergence association is
negative across all three model sizes and in the pooled
parent-controlled regression
($\beta_{\mathrm{JSD}} = -22.096$, $p = 0.035$).

We therefore treat the correlation analysis as motivation for an
intervention rather than a causal conclusion. LD-SFT tests this
hypothesis directly by reweighting supervised tokens according to
teacher--student divergence while leaving the targets unchanged. The
LD-SFT+OPSD experiments in Section~\ref{app:implementation} provide the
complementary intervention-level test of whether exploiting this
low-divergence signal yields a more trainable OPSD initialization.

\paragraph{Headroom Effect}
We compare LD-SFT and Vanilla SFT in five settings where their pre-OPSD accuracies differ by at most 0.83 points. Across three model scales and three benchmarks, LD-SFT reaches 1.25--3.75 points higher final accuracy. Easy-SFT gets a similar gain (+11.25 on AIME24) but lower final accuracy (67.50 vs.\ 72.92; Table \ref{tab:2tkc_matched_accuracy}). Headroom alone therefore does not explain LD-SFT's advantage.

\begin{table}[t]
\centering
\caption{Comparison of SFT initializations under near-matched pre-OPSD accuracy across model scales and benchmarks.}
\label{tab:2tkc_matched_accuracy}
\small
\resizebox{\linewidth}{!}{%
\begin{tabular}{llrrr}
\toprule
Model / benchmark & Initialization & Pre-OPSD & Best OPSD & Gain \\
\midrule
Qwen3-4B / AIME24 & Vanilla SFT (step 60) & 61.67 & 70.00 & +8.33 \\
 & Easy-SFT (step 100) & 56.25 & 67.50 & +11.25 \\
 & LD-SFT ($\alpha=0.25$) (step 100) & 61.25 & 72.92 & +11.67 \\
\midrule
Qwen3-4B / AIME25 & Vanilla SFT (step 100) & 54.17 & 60.42 & +6.25 \\
 & LD-SFT ($\alpha=1$) (step 100) & 54.58 & 63.75 & +9.17 \\
\midrule
Qwen3-4B / HMMT25 & Vanilla SFT (step 100) & 29.58 & 39.58 & +10.00 \\
 & LD-SFT ($\alpha=1$) (step 100) & 30.00 & 43.33 & +13.33 \\
\midrule
Qwen3-1.7B / AIME24 & Vanilla SFT (step 100) & 35.83 & 42.08 & +6.25 \\
 & LD-SFT  (step 100) & 35.00 & 44.58 & +9.58 \\
\midrule
Qwen3-8B / HMMT25 & Vanilla SFT (step 100) & 33.33 & 41.67 & +8.34 \\
 & LD-SFT  (step 100) & 33.33 & 42.92 & +9.59 \\
\bottomrule
\end{tabular}%
}
\end{table}

\section{LD-SFT Implementation and Control Experiments}
\label{app:implementation}

\paragraph{LD-SFT implementation.}
We implement LD-SFT as a modification of the same prompt--completion
CoT-SFT pipeline used by Vanilla SFT. Unless otherwise specified, all
data processing, supervised targets, optimizer settings, LoRA
configuration, batch size, sequence length, and checkpoint schedule are
identical between Vanilla SFT and LD-SFT. In particular, LD-SFT changes
only the token-level weighting of the supervised cross-entropy
objective.

For all LD-SFT experiments in the main paper, we use
\[
\tau = 1,\qquad
w_{\min}=0.8,
\]
with percentile-rank normalization of the teacher--student divergence.
Specifically, for all supervised target tokens in a minibatch, we rank
their Jensen--Shannon divergences and map the ranks to
$\hat D_t\in[0,1]$. Tied divergence values receive their average rank.
The resulting reachability score is
\[
R_t=\exp(-\hat D_t/\tau).
\]
We use the centered ``excess'' weight parameterization
\[
w_t =
\max\left(
1+\alpha(R_t-\bar R),\,
w_{\min}
\right),
\]
where $\bar R$ is the mean reachability over supervised target tokens.
We evaluate $\alpha\in\{0.25,1.0\}$ in the main experiments. Setting
$\alpha=0$ produces unit weights and exactly recovers the Vanilla
CoT-SFT objective.

\paragraph{Loss-preserving normalization.}
Because teacher--student divergence and token cross-entropy can be
correlated, simply normalizing the weights to have mean one can change
the total weighted loss and thereby introduce an unintended change in
effective optimization scale. We therefore use loss-preserving
renormalization. Given detached per-token cross-entropies
$\mathrm{CE}_t$, the final weights are
\[
\tilde w_t
=
w_t
\frac{\sum_j \mathrm{CE}_j}
     {\sum_j w_j\mathrm{CE}_j}.
\]
The cross-entropy values used to compute this normalization factor are
detached from the computation graph. Likewise, the JSD values,
reachability scores, and token weights are fully detached. Thus,
gradients flow only through the ordinary supervised cross-entropy,
and LD-SFT does not directly optimize a KL or JSD distillation loss.

\paragraph{Privileged teacher construction.}
The privileged teacher is not a separately trained or frozen model.
At every LD-SFT update, the teacher and student use the same current
model parameters and the same LoRA adapters. The student receives the
ordinary SFT prompt, whereas the teacher receives the same problem
augmented with the reference solution and the same reference-solution
framing used by the subsequent reference-conditioned OPSD stage.
The teacher forward pass is performed under
\texttt{torch.no\_grad()}, so it contributes no gradient.

No student rollouts are generated during LD-SFT. Instead, teacher and
student distributions are evaluated on exactly the same supervised
completion tokens. The implementation explicitly aligns the teacher
and student target spans, and only completion tokens that contribute
to the ordinary CoT-SFT loss receive LD-SFT weights. If the
teacher-side sequence exceeds the maximum sequence length, the
privileged reference solution is truncated while the supervised
completion is retained unchanged.

\paragraph{Teacher--student divergence.}
For the experiments reported in the main paper, token-level JSD is
computed with temperature $1.0$ and the symmetric mixture coefficient
$\beta=0.5$. To reduce the memory cost of computing full-vocabulary
JSD, we use a top-$k$ approximation with $k=128$. The support is the
union of the teacher's and student's top-$128$ tokens; duplicate
tokens are removed, and all probability mass outside this union is
collapsed into a single residual bucket. We then compute JSD over this
coarsened distribution. This construction retains information about
probability mass outside the selected support rather than
renormalizing the selected tokens to sum to one.

Divergence computation is performed in chunks of 512 target positions.
The exact full-vocabulary implementation is also supported by our code,
but is not used for the main LD-SFT runs reported here.

\paragraph{Training hyperparameters.}
All main LD-SFT runs use Qwen3-4B and are trained for 100 optimizer
updates with learning rate $5\times10^{-6}$. We use LoRA with rank
$64$ and scaling factor $128$, applied to
\texttt{q\_proj}, \texttt{k\_proj}, \texttt{v\_proj},
\texttt{o\_proj}, \texttt{gate\_proj}, \texttt{up\_proj}, and
\texttt{down\_proj}. The per-device batch size is 2 with 16 gradient
accumulation steps, giving an effective batch size of 32 for the
single-process runs. The maximum sequence length is 16,000 tokens,
training uses bfloat16 and gradient checkpointing, and checkpoints are
saved every 20 updates.

We use the same
\texttt{siyanzhao/Openthoughts\_math\_30k\_opsd}
training corpus as Vanilla SFT. Examples with an empty answer field are
removed before formatting, after which the data are split into
training and evaluation subsets using a seeded 99/1 split with random
seed 42. The supervised target is the \texttt{COT\_Reason} completion;
if a completion does not already contain a boxed answer, the target
answer is appended in boxed form. Student prompts are rendered with
Qwen3 thinking disabled.

\paragraph{Compute overhead.}
Relative to Vanilla SFT, LD-SFT requires one additional no-gradient
forward pass through the current model for the privileged teacher at
each minibatch. The ordinary gradient-carrying student forward is
unchanged. Our main configuration reuses the student logits from this
forward when constructing the detached divergence signal and therefore
does not perform an additional student forward. Consequently, the
principal computational overhead of LD-SFT is the privileged-teacher
forward together with the top-$128$ JSD computation.

The implementation additionally supports a memory-saving mode that
recomputes the student under \texttt{no\_grad()} before the
gradient-carrying forward, preventing teacher logits and
gradient-carrying student logits from coexisting in memory. We do not
enable this option in the main runs, as it adds an additional student
forward pass. We use the top-$128$ JSD approximation in the main runs
to reduce the temporary memory required by divergence computation.

\subsection{Training Dynamics and Hyperparameter Analysis}

\begin{figure}[h]
    \centering

    \begin{subfigure}[h]{0.38\linewidth}
        \centering
        \includegraphics[width=\linewidth]{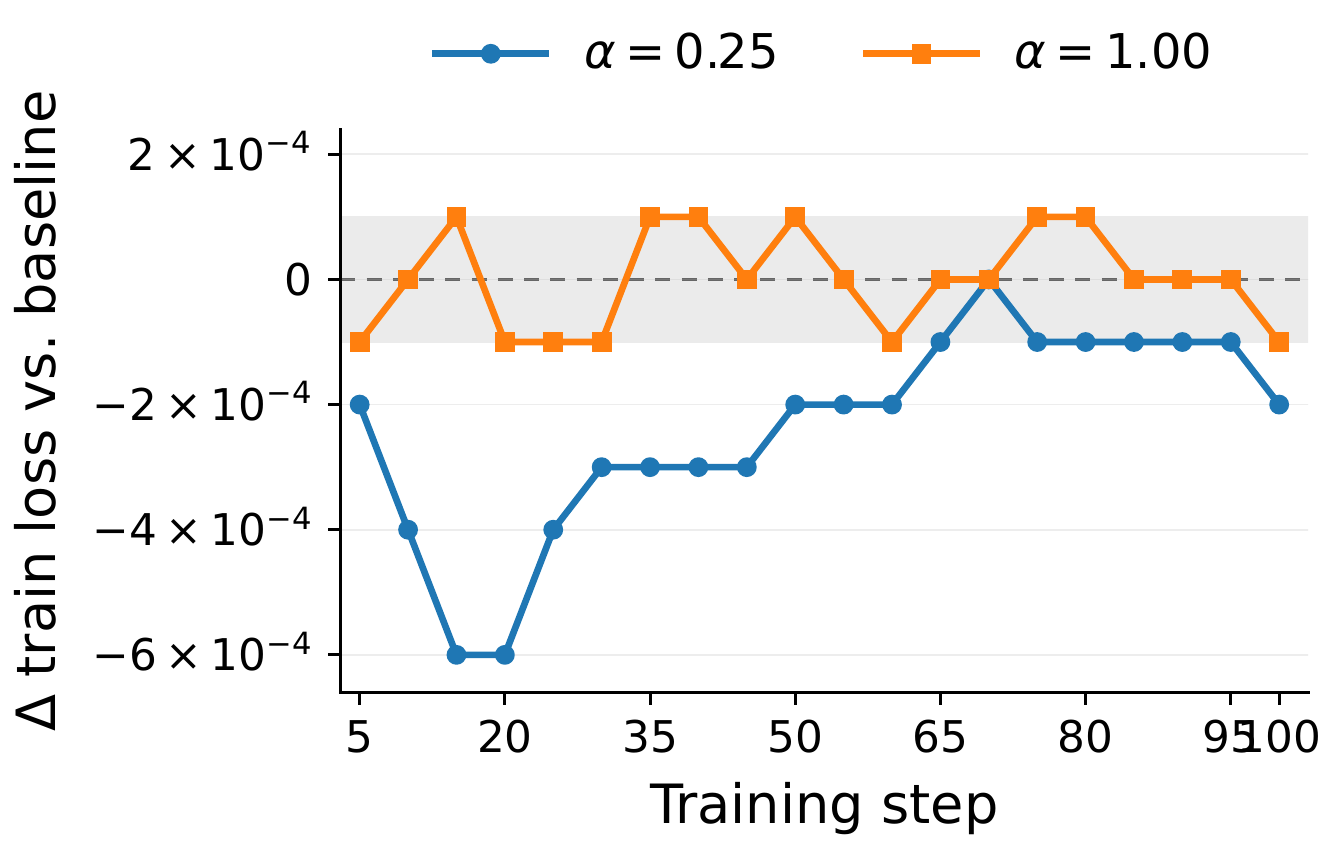}
        \label{fig:alpha-train-loss}
    \end{subfigure}
    \hspace{0.01\linewidth}
    \begin{subfigure}[h]{0.38\linewidth}
        \centering
        \includegraphics[width=\linewidth]{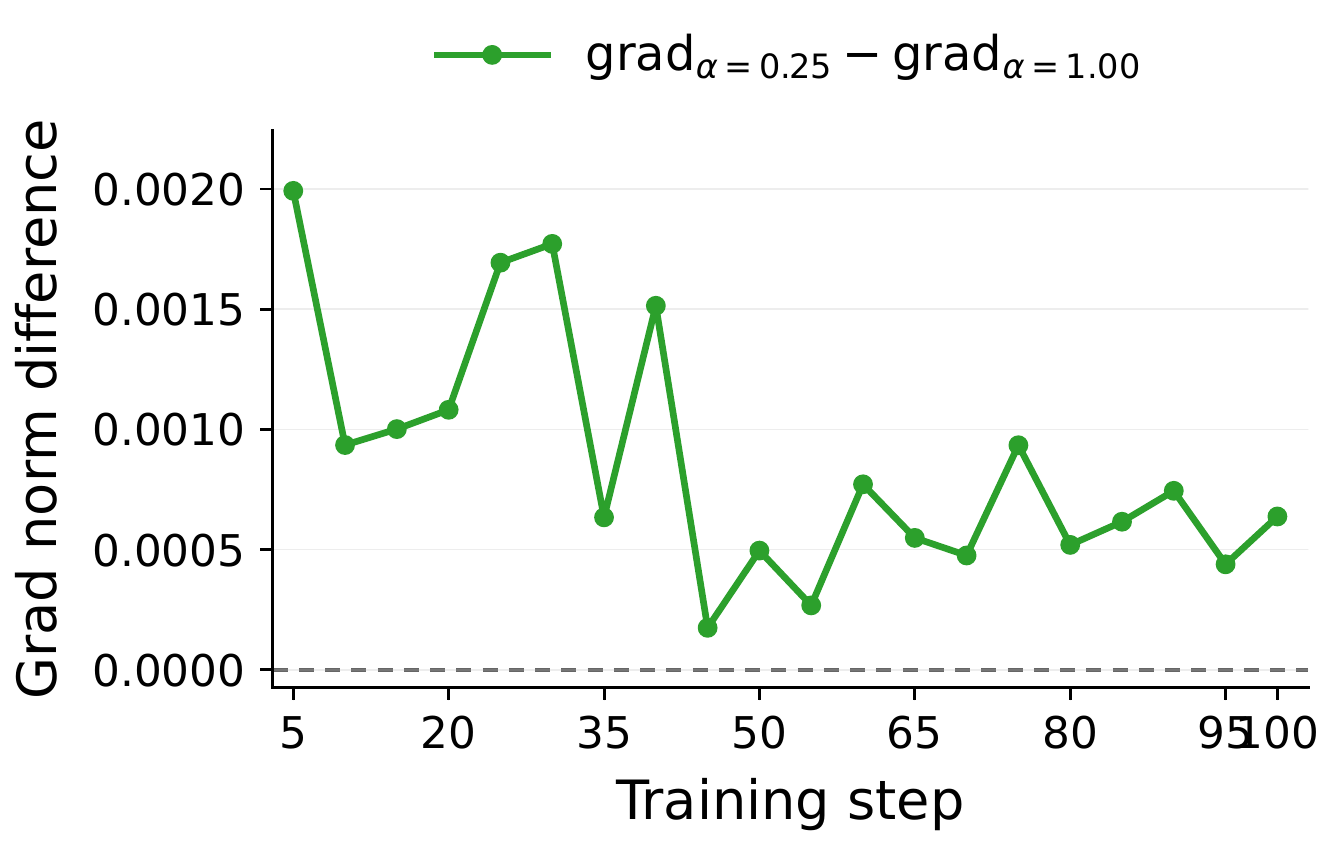}
        \label{fig:alpha-grad-diff}
    \end{subfigure}
    \vspace{-3ex}
    \caption{Effect of low-divergence reweighting strength on training. Left: loss differences from baseline remain small. Right: gradient norms are consistently larger for $\alpha=0.25$ than $\alpha=1.00$.}
    \label{fig:alpha-loss-grad-comparison}
\end{figure}

Figure~\ref{fig:alpha-loss-grad-comparison} shows that both LD-SFT variants closely follow Vanilla SFT in training loss, as expected from our loss-preserving renormalization. Interestingly, $\alpha=1$ stays closer to Vanilla SFT than $\alpha=0.25$ and also has a smaller gradient norm. One possible explanation is that stronger reweighting downweights high-divergence tokens more aggressively, leading to smaller updates. Thus, increasing $\alpha$ appears to make optimization more conservative while largely preserving the overall loss scale.

Table \ref{tab:opsd-reference-checkpoints} shows that more conservative weighting is not always better: $\alpha=0.25$ performs best on AIME24, while $\alpha=1$ is best on the harder AIME25 and HMMT25 benchmarks. This suggests that the optimal reweighting strength depends on task difficulty: easier tasks may benefit from preserving more of the broad SFT signal, whereas harder tasks may require stronger emphasis on teacher behavior reachable by the student.

Thus, $\alpha$ balances preserving the broad SFT signal against emphasizing teacher-compatible tokens, with stronger bias becoming more useful on harder tasks. More broadly, our results show that a good OPSD initialization is not defined by SFT loss alone, but by how well it prepares the student to benefit from subsequent self-distillation.

\subsection{Control Objectives and OPSD Variants}
\label{app:ldsft_baselines}

We compare LD-SFT{} against both SFT-side controls and alternative OPSD constructions. Let

$$
    \ell_t=-\log p_\theta(y_t\mid y_{<t},x)
$$

denote the token-level cross-entropy loss, and let
\(w_t^{\mathrm{LD}}\) denote the finalized token weight assigned by
LD-SFT{}.

\begin{itemize}

\item \textbf{Vanilla SFT.}
Vanilla SFT assigns unit weight to every supervised token:

$$
    w_t = 1,
    \qquad
    \mathcal{L}_{\mathrm{SFT}}
    =
    \frac{1}{N}\sum_{t=1}^{N}\ell_t.
$$

This is the standard token-level cross-entropy objective and serves as the unweighted baseline.

\item \textbf{Random-SFT (\(\alpha=0.25\)).}
Random-SFT controls for the effect of introducing non-uniform token weights without preserving their alignment with teacher--student divergence. We first compute exactly the same finalized per-token weights \(\{w_t^{\mathrm{LD}}\}\) as LD-SFT{} with \(\alpha=0.25\). Within each training example, we then independently sample a random permutation \(\pi\) of the supervised target positions and assign

$$
    w_t^{\mathrm{rand}}
    =
    w_{\pi(t)}^{\mathrm{LD}},
    \qquad
    \mathcal{L}_{\mathrm{rand}}
    =
    \frac{1}{N}\sum_t
    w_t^{\mathrm{rand}}\ell_t.
$$

Random-SFT therefore preserves the exact per-example multiset of LD-SFT{} weights while destroying their token-level correspondence with teacher--student divergence. It tests whether the benefit of LD-SFT{} can be explained simply by changing the relative contribution of supervised tokens.

\item \textbf{Easy-SFT (\(\alpha=0.25\)).}
Easy-SFT tests whether a purely student-side notion of token difficulty is sufficient. As in Random-SFT, we begin with the finalized LD-SFT{} weight multiset computed using \(\alpha=0.25\), but reassign these weights according to the student's detached token-level cross-entropy.

If

$$
    \ell_{i_1}\leq \ell_{i_2}\leq\cdots\leq\ell_{i_m}
$$

are the target tokens of an example ordered from easiest to hardest, and

$$
    w_{(1)}^{\mathrm{LD}}\geq
    w_{(2)}^{\mathrm{LD}}\geq\cdots\geq
    w_{(m)}^{\mathrm{LD}}
$$

are its finalized LD-SFT{} weights sorted from largest to smallest, then

$$
    w_{i_j}^{\mathrm{easy}}
    =
    w_{(j)}^{\mathrm{LD}},
    \qquad
    \mathcal{L}_{\mathrm{easy}}
    =
    \frac{1}{N}\sum_t
    w_t^{\mathrm{easy}}\ell_t.
$$

Cross-entropy is detached when constructing the ordering, and ties are resolved stably in token order. Thus, ``easy'' denotes tokens that the current student already predicts with low cross-entropy, testing whether generic student-side difficulty is sufficient without teacher--student distributional information.

\item \textbf{HD-SFT (\(\alpha=0.25\)).}
HD-SFT uses the same weighting strength \(\alpha=0.25\) while reversing the divergence preference of LD-SFT{}: instead of assigning larger weight to tokens with smaller teacher--student divergence \(D_t\), its weighting function is monotone increasing in \(D_t\),

$$
    D_{t_1}<D_{t_2}
    \quad\Longrightarrow\quad
    w_{t_1}^{\mathrm{HD}}
    \leq
    w_{t_2}^{\mathrm{HD}},
    \qquad
    \mathcal{L}_{\mathrm{HD}}
    =
    \frac{1}{N}\sum_t
    w_t^{\mathrm{HD}}\ell_t.
$$

This control tests whether the benefit comes specifically from prioritizing reachable, low-divergence supervision rather than from divergence-aware weighting more generally.

\item \textbf{EMA OPSD.}
Starting from the Vanilla-SFT initialization, EMA OPSD replaces the ordinary teacher parameters with an exponential moving average of the trainable student parameters. After optimizer step \(s\),

$$
    \theta^{(s)}_{\mathrm{EMA}}
    =
    \gamma\theta^{(s-1)}_{\mathrm{EMA}}
    +(1-\gamma)\theta^{(s)}_{\mathrm{student}},
    \qquad
    \gamma=0.99.
$$

The EMA parameters are used only for the teacher forward pass, while the live student parameters are optimized with the same OPSD objective.

\item \textbf{Top-\(k\) OPSD.}
Starting from the Vanilla-SFT initialization, Top-\(k\) OPSD restricts the distillation distribution at each token to the teacher's \(k=128\) most probable vocabulary entries. Writing

$$
    S_t = \operatorname{TopK}_{128}
    \bigl(p_T(\cdot\mid s_t,z)\bigr),
$$

the teacher and student distributions are renormalized on this shared support,

$$
    \tilde p_T(v)
    =
    \frac{p_T(v)}
         {\sum_{u\in S_t}p_T(u)},
    \qquad
    \tilde p_S(v)
    =
    \frac{p_S(v)}
         {\sum_{u\in S_t}p_S(u)},
    \qquad v\in S_t,
$$

and the usual OPSD divergence is replaced by

$$
    D_t^{\mathrm{top}\text{-}k}
    =
    \operatorname{JSD}
    \bigl(\tilde p_T,\tilde p_S\bigr).
$$

\end{itemize}

Unless stated otherwise, Random-SFT, Easy-SFT, and HD-SFT all use \(\alpha=0.25\), matching the corresponding LD-SFT{} setting so that the controls differ in \emph{which tokens receive large weights}, rather than in the overall weighting strength.

Across the complete three-seed evaluations, OPSD consistently improves over its corresponding SFT initialization. On AIME 2024, the highest mean OPSD performance is obtained from LD-SFT with $\alpha=0.25$. On AIME 2025, both LD-SFT initializations yield higher best OPSD means than the Vanilla-SFT initialization.

\subsection{Control Experiment Setup and Checkpoint-Averaged Results}

\begin{table*}[t]
\centering
\caption{
Comparison of downstream OPSD average@8 accuracy (\%)
across SFT initialization and OPSD variants on AIME24 and AIME25.
All methods use a 100-step SFT initialization and are evaluated
at OPSD checkpoints 25, 50, 75, and 100.
EMA OPSD uses a decay rate of 0.99, and Top-k OPSD uses $k=128$.
Bold values indicate the highest accuracy at each OPSD checkpoint
within each benchmark.
}
\label{tab:sft_variants_opsd_checkpoints}
\resizebox{\textwidth}{!}{
\begin{tabular}{lcccc|cccc}
\toprule
& \multicolumn{4}{c|}{\textbf{AIME24}}
& \multicolumn{4}{c}{\textbf{AIME25}} \\
\cmidrule(lr){2-5}
\cmidrule(lr){6-9}
\textbf{Variant}
& \textbf{25} & \textbf{50} & \textbf{75} & \textbf{100}
& \textbf{25} & \textbf{50} & \textbf{75} & \textbf{100} \\
\midrule

Vanilla-SFT + OPSD
& 68.75 & 67.92 & 67.08 & 69.17
& 56.25 & 59.17 & 56.67 & 60.42 \\

Vanilla-SFT + EMA OPSD
& 66.67 & 70.00 & 70.00 & 63.33
& 58.75 & 58.75 & 55.83 & 58.75 \\

Vanilla-SFT + Top-k OPSD
& 66.67 & 66.25 & \textbf{71.25} & 65.42
& 60.00 & 62.08 & \textbf{60.00} & 60.42 \\

\midrule

EASY-SFT + OPSD
& 63.75 & 65.42 & 67.50 & 67.50
& 61.67 & 59.58 & 57.08 & 59.17 \\

Random-SFT + OPSD
& 68.75 & 68.75 & 67.50 & 69.58
& 58.33 & 57.50 & 56.25 & 58.75 \\

HD-SFT + OPSD
& 69.17 & 69.58 & 68.33 & \textbf{70.42}
& 59.17 & 57.92 & 54.17 & 60.00 \\

\midrule

LD-SFT ($\alpha=0.25$) + OPSD
& 68.33 & \textbf{72.92} & 70.00 & \textbf{70.42}
& 61.67 & 62.08 & \textbf{60.00} & 57.50 \\

LD-SFT ($\alpha=1$) + OPSD
& \textbf{69.58} & 70.00 & 67.50 & 70.00
& \textbf{63.75} & \textbf{62.92} & 57.08 & \textbf{62.50} \\

\bottomrule
\end{tabular}
}
\end{table*}

\begin{table}[h]
\centering
\caption{
Average downstream OPSD performance across checkpoints 25, 50, 75, and 100.
$\Delta$ denotes the difference between the checkpoint-averaged OPSD performance
and the corresponding pre-OPSD parent.
}
\label{tab:avg_opsd_checkpoints}
\resizebox{\linewidth}{!}{
\begin{tabular}{lcccc}
\toprule
\textbf{Method}
& \multicolumn{2}{c}{\textbf{AIME24}}
& \multicolumn{2}{c}{\textbf{AIME25}} \\
\cmidrule(lr){2-3}
\cmidrule(lr){4-5}
& \textbf{Avg. OPSD}
& $\boldsymbol{\Delta}$ \textbf{vs. Parent}
& \textbf{Avg. OPSD}
& $\boldsymbol{\Delta}$ \textbf{vs. Parent} \\
\midrule
No SFT (Base) + OPSD
& 26.35 & +3.43	
& 20.21 & +3.13 \\

Vanilla SFT + OPSD
& 68.23 & +4.06
& 58.13 & +3.96 \\

\quad + EMA OPSD
& 67.50 & +3.33
& 58.02 & +3.85 \\

\quad + Top-k OPSD
& 67.40 & +3.23
& 60.62 & +6.46 \\

Random-SFT + OPSD
& 68.65 & +5.73
& 57.71 & +6.04 \\

Easy-SFT + OPSD
& 66.04 & +9.79
& 59.38 & +9.38 \\

HD-SFT + OPSD
& 69.38 & +8.54
& 57.81 & +7.40 \\

\textbf{LD-SFT ($\alpha=0.25$) + OPSD}
& \textbf{70.42} & \textbf{+9.17}
& 60.31 & \textbf{+9.48} \\

\textbf{LD-SFT ($\alpha=1$) + OPSD}
& 69.27 & +8.44
& \textbf{61.56} & +6.98 \\

\bottomrule
\end{tabular}
}
\end{table}
We use the same model, SFT data, privileged-reference teacher, OPSD training
procedure, and evaluation protocol as in Section~\ref{sec:why_initialization}. All SFT
variants are trained for 100 steps so that the comparison remains in the
short-warm-up regime for which low divergence is predictive of downstream OPSD
gain. In addition to AIME24 and AIME25, we evaluate on HMMT25 to test whether the effect transfers beyond the
benchmarks used to motivate the method.

We compare LD-SFT against both SFT-side and OPSD-side alternatives.

\begin{itemize}
\item \textbf{Vanilla SFT.}
Standard token-level cross-entropy training without reweighting.

\item \textbf{Random-SFT.}
We first compute exactly the same finalized token weights as LD-SFT and
then, independently within each training example, randomly permute those
weights across supervised target tokens. This preserves the per-example
multiset of weights while destroying their alignment with token divergence,
controlling for the possibility that redistributing the relative
contribution of tokens is itself beneficial.

\item \textbf{Easy-SFT.}
We use the same finalized weight multiset as LD-SFT but reassign it
according to the student's detached per-token cross-entropy. Within each
example, target tokens are sorted from lowest to highest cross-entropy and
assigned the available weights from largest to smallest, with ties resolved
stably in token order. Thus, ``easy'' denotes tokens that the current
student already predicts with low cross-entropy, testing whether generic
student-side difficulty is sufficient without teacher--student
distributional information.

\item \textbf{HD-SFT.}
We reverse the divergence preference of LD-SFT so that larger
teacher--student JSD receives larger weight. This tests whether the benefit
comes specifically from prioritizing reachable, low-divergence supervision
rather than from divergence-aware weighting more generally.

\item \textbf{EMA OPSD.}
Starting from the Vanilla-SFT initialization, the teacher uses an
exponential moving average of the trainable student parameters, updated
after each optimizer step as
$\theta_{\mathrm{EMA}}\leftarrow
0.99\theta_{\mathrm{EMA}}+0.01\theta_{\mathrm{student}}$.
The live student parameters are used for optimization.

\item \textbf{Top-$k$ OPSD.}
Starting from the Vanilla-SFT initialization, at each distilled token we
restrict both teacher and student distributions to the teacher's top-$128$
vocabulary entries, renormalize both distributions over this support, and
compute the same JSD objective on the resulting truncated distributions.

\end{itemize}

We evaluate LD-SFT itself with $\alpha\in\{0.25,1\}$. The SFT-side controls test
whether the effect is attributable specifically to low teacher--student
divergence rather than to generic token reweighting or token difficulty, while
the OPSD-side controls test whether comparable improvements can instead be
obtained by modifying the subsequent distillation stage while retaining the
standard SFT initialization.

\subsection{Multi-Seed SFT and OPSD Evaluation}
\label{sec:multiseed-opsd}


\begin{table}[h]
  \centering
  \caption{SFT checkpoint-100 performance and the best OPSD performance obtained from each SFT initialization. Results are mean $\pm$ standard deviation of avg@8 (\%) across three seeds.}
  \label{tab:multiseed-opsd}
  \begin{tabular}{lrr}
    \toprule
    Method & AIME 2024 & AIME 2025 \\
    \midrule
    Vanilla SFT ($\alpha=0$)
      & $63.89 \pm 1.27$
      & $54.03 \pm 0.64$ \\
    + OPSD
      & $\mathbf{69.44 \pm 0.48}$
      & $\mathbf{60.14 \pm 1.05}$ \\
    \midrule
    LD-SFT ($\alpha=1$)
      & $60.83 \pm 2.50$
      & $51.81 \pm 4.11$ \\
    + OPSD
      & $\mathbf{69.58 \pm 0.42}$
      & $\mathbf{62.36 \pm 0.24}$ \\
    \midrule
    LD-SFT ($\alpha=0.25$)
      & $61.39 \pm 2.71$
      & 54.79$\pm$0.88\\
    + OPSD
      & $\mathbf{70.56 \pm 2.29}$
      & $\mathbf{62.92 \pm 1.82}$ \\
    \bottomrule
  \end{tabular}
\end{table}

We evaluate the robustness of OPSD across multiple SFT initializations using three training seeds. Specifically, we report results for the original seed-0 run and two new replicates with master seeds 123 and 456. For the new replicates, a single master seed is propagated consistently through both stages of training. During SFT, the master seed determines the training-data order, LoRA initialization, and dropout randomness. During OPSD, the same master seed determines the optimization/data order, PyTorch randomness, and rollout-generation randomness. Each OPSD run is therefore paired with, and initialized from, the SFT checkpoint produced by the same method and the same seed; in all cases, OPSD starts from the corresponding SFT checkpoint at step 100.

The seed-0 run follows the earlier seeding regime used in our original experiments. In this run, SFT uses Trainer seed 42, the LoRA initialization does not depend on the training seed, and OPSD uses a vLLM seed of 0. Apart from these seeding differences, the training recipe and hyperparameters are held fixed across seeds. For evaluation, we fix the vLLM seed to 0 for every run, independently of the training seed. Thus, the variation reported across seeds primarily reflects randomness introduced during SFT and OPSD training rather than changes in the evaluation-time sampling seed.

Table~\ref{tab:multiseed-opsd} reports SFT performance at checkpoint 100 and the best OPSD performance obtained from that SFT initialization. OPSD is evaluated at steps 25, 50, 75, and 100, and for each method and benchmark we report the checkpoint with the highest mean across the three seeds. We report only results for which all three seeds have complete evaluations. Results are reported as mean $\pm$ sample standard deviation of avg@8.

\subsection{ Optimization Scale and Renormalization}
We clarify that LD-SFT's gains stem from low-divergence token weighting rather than optimization-scale differences, as supported by two findings:
\paragraph{Comparable optimization scales among Easy-SFT, Random-SFT, and LD-SFT.} Without renormalization, gradient norms differ by at most 5.8\% and checkpoint-level update magnitudes by only 1.7\% across LD-SFT, Easy-SFT, and Random-SFT, making optimization scale an unlikely explanation for LD-SFT's gains.

\begin{table}[t]
\centering
\caption{Comparison of checkpoint-level update magnitudes and gradient norms across LD-SFT and control baselines.}
\label{tab:6ccy_optimization_scale}
\small
\begin{tabular}{lcc}
\toprule
Method & Mean checkpoint-level update magnitude & Gradient norm \\
\midrule
LD-SFT ($\alpha=0.25$) & 0.005257 & 0.0385 \\
LD-SFT ($\alpha=1$) & 0.005304 & 0.0377 \\
Random-SFT & 0.005348 & 0.0399 \\
Easy-SFT & 0.005325 & 0.0379 \\
\bottomrule
\end{tabular}
\end{table}

\paragraph{Persistent gains of LD-SFT without renormalization.} We re-ran LD-SFT without renormalization (see the table below), ensuring all three methods use well-controlled set-up that differs only in token-weight assignment. LD-SFT still outperforms both baselines.

\begin{table}[t]
\centering
\caption{Mean avg@8 across AIME24, AIME25, and HMMT25 after OPSD training, comparing Random-SFT, Easy-SFT, and LD-SFT without weight renormalization.}
\label{tab:6ccy_no_renorm}
\small
\begin{tabular}{lc}
\toprule
Method & Mean avg@8 \\
\midrule
Random-SFT + OPSD & 56.53 \\
Easy-SFT + OPSD & 56.53 \\
No-renorm LD-SFT ($\alpha=0.25$) + OPSD & 57.08 \\
No-renorm LD-SFT ($\alpha=1$) + OPSD & 58.06 \\
\bottomrule
\end{tabular}
\end{table}

\subsection{LD-SFT Generalization}

\noindent\textbf{LD-SFT's benefit generalizes to coding tasks.} To assess generalization, we compare OPSD initialized from LD-SFT versus Vanilla SFT on coding tasks. Both use 3,240 OpenCodeReasoning \citep{ahmad2025opencodereasoningadvancingdatadistillation} examples for 100 SFT steps, followed by 100 reference-conditioned OPSD steps. Evaluated on 200 LiveCodeBench AtCoder problems \citep{jain2024livecodebenchholisticcontaminationfree}, LD-SFT initialization achieves a higher best score and outperforms Vanilla SFT at three of four OPSD checkpoints.

\begin{table}[t]
\centering
\caption{LiveCodeBench AtCoder results with Qwen3-4B.}
\label{tab:t9gg_coding}
\small
\resizebox{\linewidth}{!}{%
\begin{tabular}{lrrrrrrr}
\toprule
Initialization & Base (Pre-SFT) & Pre-OPSD & Step 25 & Step 50 & Step 75 & Step 100 & Best \\
\midrule
Vanilla SFT & 28.19 & 36.19 & 48.38 & 48.38 & 47.75 & 48.31 & 48.38 \\
LD-SFT ($\alpha=0.25$) & 28.19 & 36.94 & 49.13 & 47.06 & 49.06 & 48.50 & 49.13 \\
\bottomrule
\end{tabular}%
}
\end{table}

\noindent\textbf{LD-SFT can be transferred to models other than Qwen3-4B.} Following OPSD \citep{zhao2026selfdistilled} and its subsequent variants like U-OPSD \citep{li2026onpolicyselfdistillationsupervision} and $\beta$-OPSD \citep{xu2026betaopsdderivingpolicyoptimization}, we use the Qwen3 family because its thinking and non-thinking modes enable the setup of thinking teacher with non-thinking student used in the official OPSD repository. To evaluate generalization across model scales, we additionally test Qwen3-1.7B and Qwen3-8B. As shown below, LD-SFT initialization consistently outperforms Vanilla SFT initialization in final OPSD accuracy across all three benchmarks at both scales.

\begin{table}[t]
\centering
\caption{Cross-scale results comparing Vanilla SFT and LD-SFT initialization on Qwen3-1.7B and Qwen3-8B. Numbers in parentheses indicate gains over the corresponding SFT checkpoint.}
\label{tab:2tkc_cross_scale}
\small
\begin{tabular}{llccc}
\toprule
Model & Method / stage & AIME24 ($\Delta$) & AIME25 ($\Delta$) & HMMT25 ($\Delta$) \\
\midrule
1.7B & Vanilla SFT & 35.83 & 26.25 & 15.83 \\
 & + OPSD & 42.08 (+6.25) & 32.50 (+6.25) & 20.42 (+4.59) \\
1.7B & LD-SFT & 35.00 & 31.25 & 17.50 \\
 & + OPSD & 44.58 (+9.58) & 34.58 (+3.33) & 22.50 (+5.00) \\
\midrule
8B & Vanilla SFT & 65.83 & 55.00 & 33.33 \\
 & + OPSD & 73.75 (+7.92) & 62.92 (+7.92) & 41.67 (+8.34) \\
8B & LD-SFT & 65.42 & 49.58 & 33.33 \\
 & + OPSD & 75.00 (+9.58) & 63.33 (+13.75) & 42.92 (+9.59) \\
\bottomrule
\end{tabular}
\end{table}

\noindent\textbf{LD-SFT can be transferred to other distillation methods like SDFT \citep{shenfeld2026selfdistillationenablescontinuallearning}.}
To test the generalizability of LD-SFT on other self-distillation methods, we also compare SDFT \citep{shenfeld2026selfdistillationenablescontinuallearning} initiated from LD-SFT and SFT. As shown in Table \ref{tab:2tkc_sdft}, LD-SFT ($\alpha$=0.25) improves SDFT on AIME25 and HMMT25, reflecting that our conclusion does not change while transferring to other self-distillation methods.

\begin{table}[t]
\centering
\caption{SDFT results with different SFT initialization methods on AIME24, AIME25, and HMMT25.}
\label{tab:2tkc_sdft}
\small
\begin{tabular}{lccc}
\toprule
Method & AIME24 & AIME25 & HMMT25 \\
\midrule
Vanilla SFT + SDFT & 65.83 & 55.00 & 37.50 \\
LD-SFT ($\alpha=0.25$) + SDFT & 65.83 & 58.75 & 39.58 \\
LD-SFT ($\alpha=1.0$) + SDFT & 66.67 & 55.83 & 35.00 \\
\bottomrule
\end{tabular}
\end{table}

\noindent\textbf{LD-SFT remains effective with longer SFT training.} After 500 SFT steps, LD-SFT improves checkpoint-averaged OPSD on pooled AIME24+AIME25 by +1.15 points over Vanilla SFT (62.60\% vs. 61.46\%), compared with +2.19 points after 100 steps.
Although LD-SFT achieves lower JSD during the first 100 steps, its JSD slightly exceeds Vanilla SFT at steps 200--500 (long-train SFT). This aligns with our Figure \ref{fig:overtraining_jsd}, where the negative correlation between JSD and OPSD gain weakens or reverses in long-train SFT. A possible explanation is that LD-SFT prioritizes low-divergence tokens, accelerating early learning. However, as both methods eventually learn these tokens, LD-SFT's continued underweighting of high-divergence tokens may hinder further JSD reduction.

\begin{table}[t]
\centering
\caption{Short- versus long-train SFT (100 vs.\ 500 steps). Pooled AIME24+AIME25 avg@8 (\%).}
\label{tab:t9gg_long_sft}
\small
\begin{tabular}{llcc}
\toprule
SFT warm-up & Method & Mean OPSD & Best OPSD \\
\midrule
100 steps & Vanilla & 63.18 & 64.80 \\
100 steps & LD-SFT ($\alpha=0.25$) & 65.37 (+2.19) & 67.50 (+2.70) \\
500 steps & Vanilla & 61.46 & 62.30 \\
500 steps & LD-SFT & 62.60 (+1.15) & 63.54 (+1.25) \\
\bottomrule
\end{tabular}
\end{table}

\begin{table}[t]
\centering
\caption{Full-vocabulary on-policy JSD across SFT checkpoints with Qwen3-4B.}
\label{tab:t9gg_long_jsd}
\small
\begin{tabular}{lcc}
\toprule
SFT step & Vanilla mean JSD & LD-SFT ($\alpha=0.25$) mean JSD \\
\midrule
20  & 0.015131 & 0.015109 $\downarrow$ \\
40  & 0.015569 & 0.015356 $\downarrow$ \\
60  & 0.020101 & 0.019979 $\downarrow$ \\
80  & 0.019767 & 0.019632 $\downarrow$ \\
100 & 0.019496 & 0.019417 $\downarrow$ \\
200 & 0.016020 & 0.016176 $\uparrow$ \\
300 & 0.015611 & 0.015745 $\uparrow$ \\
400 & 0.015324 & 0.015443 $\uparrow$ \\
500 & 0.015397 & 0.015399 $\uparrow$ \\
\bottomrule
\end{tabular}
\end{table}

\subsection{Efficiency Analysis of LD-SFT}
\label{app:w5_cost_benefit}

We report memory and runtime (Table~\ref{tab:sft_memory_runtime}),
truncation rates (Table~\ref{tab:opsd_truncation}), and rollout
lengths (Table~\ref{tab:opsd_rollout_lengths}).

\paragraph{Comparable memory and runtime.}
Table~\ref{tab:sft_memory_runtime} compares SFT memory and runtime
on one H100 80GB GPU under identical settings and seeds.
LD-SFT adds negligible peak GPU memory (27.34 vs.\ 27.33 GB)
because the teacher forward pass is gradient-free.
Although it does increase SFT training time, it adds only
roughly 5\% to total training cost since the downstream OPSD
accounts for over 80\% of training time.

\paragraph{Matched training budget.}
The extra training time of LD-SFT corresponds to additional
Vanilla SFT training steps. Spending this budget on longer
Vanilla SFT does not close the gap: extending Vanilla SFT
to 500 steps even worsens downstream OPSD (61.46 at 500 steps vs.\ 63.18
at 100 steps).
LD-SFT's advantage therefore comes from how the SFT signal
is weighted, not from extra compute.

\paragraph{Comparable truncation and rollout cap.}
We follow the original OPSD setup \cite{zhao2026selfdistilled} and use a
1,024-token completion cap. Under this cap, the truncation
rate is high (about 87--96\%) for all initializations,
including Vanilla SFT, and generated-token counts are
nearly identical across methods
(Tables~\ref{tab:opsd_rollout_lengths}
and~\ref{tab:opsd_truncation}).
Truncation therefore affects all methods equally and does
not favor LD-SFT.

Moreover, OPSD does not rely on a final-answer reward:
the teacher provides dense token-level supervision on
every prefix of the student rollout, so truncated
trajectories still provide supervision on all generated
tokens. Finally, all evaluations use a 30,000-token
generation budget (Appendix~A.4), so LD-SFT's gains hold
under full-length generation at test time.

\begin{table}[h!]
\centering
\caption{SFT memory and runtime on Qwen3-4B using
one H100 80GB GPU.}
\label{tab:sft_memory_runtime}
\small
\setlength{\tabcolsep}{5pt}
\begin{tabular}{lccccc}
\toprule
Method &
\shortstack{Peak allocated\\memory (GB)} &
\shortstack{Peak reserved\\memory (GB)} &
\shortstack{Step time\\(s)} &
\shortstack{SFT time\\100 steps (s)} &
\shortstack{Total SFT + OPSD\\time (h)} \\
\midrule
Vanilla SFT
& 27.33 & 57.21 & $14.03 \pm 0.98$
& $\approx 1{,}403$ & $\approx 2.54$--$3.40$ \\

LD-SFT ($\alpha = 0.25$)
& 27.34 & 62.96 & $19.84 \pm 1.38$
& $\approx 1{,}984$ & $\approx 2.68$--$3.53$ \\

LD-SFT ($\alpha = 1$)
& 27.34 & 62.96 & $19.80 \pm 1.38$
& $\approx 1{,}980$ & $\approx 2.66$--$3.50$ \\
\bottomrule
\end{tabular}
\end{table}

\begin{table}[h!]
\centering
\caption{EOS-missing (truncation) rate across OPSD
training stages, initialized from 100 steps of SFT
variants (\%).}
\label{tab:opsd_truncation}
\small
\setlength{\tabcolsep}{10pt}
\begin{tabular}{lccc}
\toprule
SFT variant & Step 5 & Step 50 & Step 95 \\
\midrule
Vanilla
& 91.67 & 89.38 & 96.25 \\
Random
& 91.15 & 87.50 & 93.75 \\
Easy
& 91.15 & 88.75 & 93.75 \\
HD
& 89.06 & 91.88 & 95.00 \\
LD ($\alpha = 0.25$)
& 90.62 & 94.38 & 90.00 \\
LD ($\alpha = 1$)
& 92.71 & 92.50 & 88.75 \\
\bottomrule
\end{tabular}
\end{table}

\begin{table}[h!]
\centering
\caption{Sampled OPSD training rollouts under a
1,024-token completion cap.}
\label{tab:opsd_rollout_lengths}
\small
\setlength{\tabcolsep}{10pt}
\begin{tabular}{lcc}
\toprule
Initialization &
\shortstack{Mean tokens\\per rollout} &
Total sampled tokens \\
\midrule
Vanilla SFT-100
& 998.9 & 3,068,649 \\
LD ($\alpha = 0.25$)
& 999.3 & 3,069,982 \\
LD ($\alpha = 1$)
& 996.5 & 3,061,369 \\
\bottomrule
\end{tabular}
\end{table}

\end{document}